\RequirePackage{fix-cm}
\documentclass[11pt,letterpaper]{article}

\usepackage[margin=1in]{geometry}
\usepackage[T1]{fontenc}
\usepackage{times}
\usepackage{microtype}

\usepackage{mathtools}
\usepackage{amssymb}
\usepackage{amsthm}

\usepackage{enumitem}
\usepackage{graphicx}
\usepackage{subcaption}
\usepackage{booktabs}
\usepackage{multirow}
\usepackage[table]{xcolor}
\usepackage[most]{tcolorbox}
\usepackage{algorithm}
\usepackage{algpseudocode}

\usepackage[round,authoryear]{natbib}
\setcitestyle{citesep={;},aysep={,},yysep={;}}
\usepackage[hidelinks]{hyperref}

\newcommand{\E}{\mathbb{E}}
\newcommand{\KL}{D_{\mathrm{KL}}}
\newcommand{\defeq}{\coloneq}
\DeclareMathOperator{\Normalize}{Normalize}

\newtheorem{hypothesis}{Hypothesis}
\theoremstyle{plain}
\newtheorem{theorem}{Theorem}[section]
\newtheorem{proposition}[theorem]{Proposition}
\newtheorem{lemma}[theorem]{Lemma}
\newtheorem{corollary}[theorem]{Corollary}
\theoremstyle{definition}
\newtheorem{definition}[theorem]{Definition}
\newtheorem{assumption}[theorem]{Assumption}
\theoremstyle{remark}
\newtheorem{remark}[theorem]{Remark}

\newtcolorbox{contribbox}[1][]{%
  enhanced,
  breakable,
  colback=orange!8,
  colframe=orange!45!black,
  boxrule=0.6pt,
  arc=2mm,
  left=4pt,right=4pt,top=4pt,bottom=4pt,
  #1
}

\definecolor{highlightgreen}{RGB}{235, 250, 235}
\definecolor{textgreen}{RGB}{0, 120, 0}
\definecolor{textblue}{RGB}{0, 0, 180}
\newcommand{\gain}[1]{\fontsize{11pt}{7pt}\selectfont\color{textgreen}\raisebox{1pt}{#1}}
\newcommand{\breakthrough}[1]{\cellcolor{highlightgreen}\textbf{#1}}
\newcommand{\best}[1]{\textbf{#1}}

\title{Laplacian Flows for Policy Learning}
\author{%
  \begin{tabular}{@{}cc@{}}
    \makebox[0.34\textwidth]{\textbf{Xingrui Gu\textsuperscript{1}}} &
    \makebox[0.34\textwidth]{\textbf{Chuyi Jiang\textsuperscript{2}}} \\
    {\footnotesize\texttt{xingrui\_gu@berkeley.edu}} &
    {\footnotesize\texttt{cj2792@columbia.edu}} \\[0.6em]
    \multicolumn{2}{@{}c@{}}{\textbf{Luckeciano Carvalho Melo\textsuperscript{3}}} \\
    \multicolumn{2}{@{}c@{}}{\footnotesize\texttt{luckeciano.carvalho.melo@cs.ox.ac.uk}} \\[0.6em]
    \textbf{Mengyue Yang\textsuperscript{4}} &
    \textbf{Lin Li\textsuperscript{3}} \\
    {\footnotesize\texttt{mengyue.yang@bristol.ac.uk}} &
    {\footnotesize\texttt{lin.li@cs.ox.ac.uk}} \\[0.9em]
    \multicolumn{2}{@{}c@{}}{\small
      \textsuperscript{1}\,University of California, Berkeley\qquad
      \textsuperscript{2}\,Columbia University} \\[0.15em]
    \multicolumn{2}{@{}c@{}}{\small
      \textsuperscript{3}\,University of Oxford\qquad
      \textsuperscript{4}\,University of Bristol}
  \end{tabular}%
}
\date{}

\begin{document}

\maketitle

\begin{abstract}
Modern AI systems improve task performance through local policy updates, yet gains on the current training objective can come at the expense of previously acquired behaviours, a risk that conservative single-step updates alone do not eliminate. To guide adaptation with a reference to accumulated experience, we draw on geometric measure theory and model historical policies as samples from an experience-induced, locally low-dimensional manifold in Wasserstein space. We introduce Policy Laplacian Trace (PLT), an evolving trajectory map that uses geometric relations among relevant historical policies to regularise subsequent updates. Unlike Wasserstein constraints imposed only between successive iterates, PLT relates each candidate update to multiple historical policies. A history-induced graph Dirichlet energy translates these geometric relations into a Laplacian-type correction to the task-driven update, bringing trajectory-level geometric context into local optimisation. Learning shapes the map, while its evolving graph geometry guides subsequent policy updates. We instantiate PLT in reinforcement learning and language-model training, using a scalable semantic-transport proxy for the latter. Experiments with PPO and MAPPO on Atari, MuJoCo, and StarCraft II show improvements in final performance and sample efficiency. Controlled language-model stress tests show gains in robustness to contradictory evidence, long-range factual recall, and few-shot generalisation. On the recall task, Qwen3-4B improves weighted token accuracy by 4.83\%, with a 3.56\% increase in median training-step time under the tested configuration. This feedback between policy evolution and its geometric map suggests a potential role for experience-induced geometry in recursive learning.
\end{abstract}

\section{Introduction}

\begin{figure}[h]
    \centering  \includegraphics[width=0.7\linewidth]{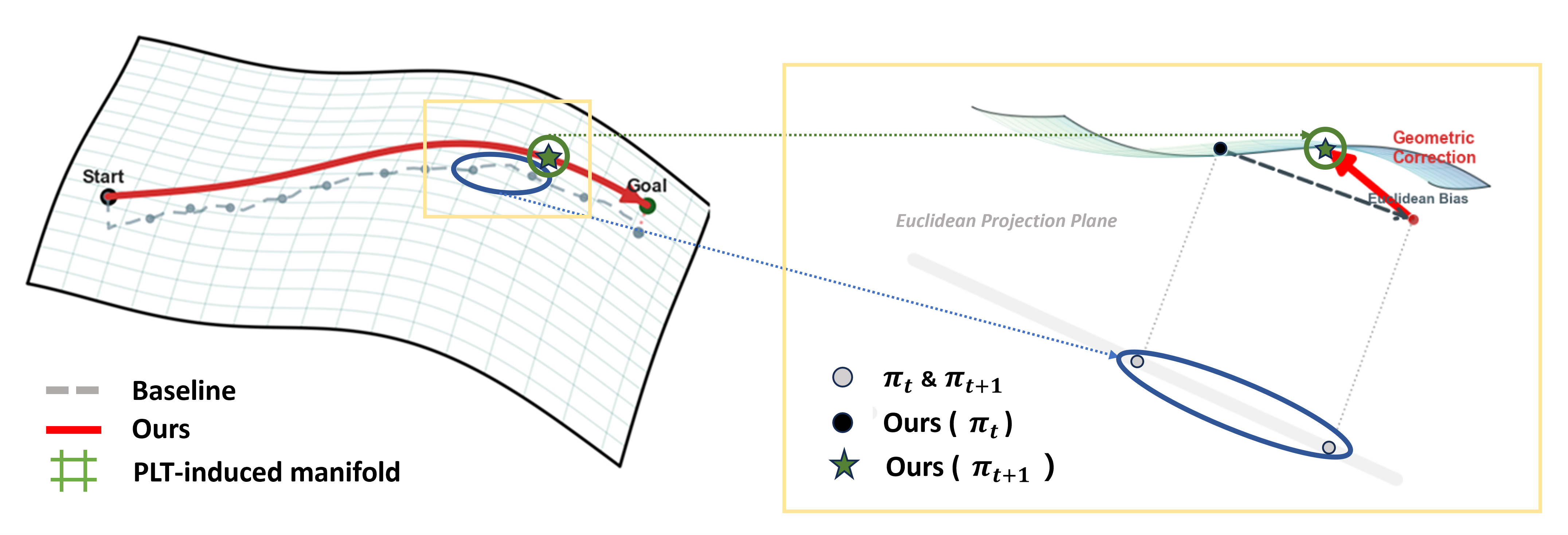}
    \caption{An illustration on how policies change over the course of training in a Wasserstein manifold. Policies lie on an (idealized) low-dimensional Wasserstein policy manifold, with the gray dot denoting the current policy $\pi_t$. A standard update computed in a Euclidean proxy space (parameter/KL--Fisher geometry) follows the dashed direction, introducing an \emph{Euclidean bias} that can drift off the manifold and yield misaligned transport-scale changes. PLT adds an experience-induced geometric correction (red) to realign the step with the manifold, producing $\pi_{t+1}$ (green star). Dashed vertical projections emphasize that small Euclidean/KL-constrained steps may correspond to large $W_2$ displacements. \textbf{Left:} top-down view of update directions. \textbf{Right:} side view of off-manifold drift and correction.}
    \label{fig:intro}
\end{figure}
\label{sec:intro}

Much of modern machine learning improves predictions and decisions through iterative parameter updates. In reinforcement-learning agents and language models \citep{zhao2023survey,wang2020reinforcement}, these updates also reshape conditional distributions over actions or tokens. We represent such behaviour by a policy $\pi_{\theta}(\cdot\mid x)\in\mathcal{P}(\mathcal{A})$, where $x$ denotes a state, context, or prompt and $\mathcal{A}$ the action space \citep{doob1941probability,ash2000probability}. For fixed $x$, training therefore traces a behavioural trajectory $\{\pi_{\theta_t}(\cdot\mid x)\}_t$, not merely a sequence of parameter vectors. However, constraining individual updates does not, by itself, prevent cumulative behavioural drift. This motivates a historical reference for learning: can past policies be organised into an \emph{evolving geometric map} that guides subsequent updates? To quantify relations between these behavioural landmarks, we equip $\mathcal{A}$ with a task-semantic ground metric and compare policy distributions with finite second moments using the induced 2-Wasserstein distance $W_2$ on $\mathcal{P}_2(\mathcal{A})$ \citep{villani2008optimal}.

Constructing such a map requires understanding the geometric structure of policy history. Inspired by geometric measure theory and the interplay between directional organisation and concentration in Kakeya-type problems \citep{wang2025assouad}, we propose an \emph{experience-induced policy manifold hypothesis}: locally coherent policy histories can be modelled as samples from a locally low-dimensional manifold in Wasserstein space.\footnote{This conceptually echoes geometric reduction \citep{crooks2022symplectic}, but infers geometry from experience rather than explicit symmetries.} Appendix~\ref{app:manifold_diagnostics} provides empirical motivation: in the reported setting, policy snapshots have an estimated effective dimension of approximately $46$ versus roughly $10^6$ model parameters, yielding a parameter-count-to-effective-dimension ratio exceeding $2\times10^4$.

This policy-centred view differs from the data manifold hypothesis \citep{bengio2013representation,fefferman2016testing,narayanan2009sample}: its geometric samples are the learner's own policies, rather than observations. Wasserstein gradient flows and Laplacian learning motivate regularisation in this distributional geometry \citep{ambrosio2005gradient,chow2019partial,oliver2025laplace}. Our approach complements policy-gradient, actor--critic and value-based methods \citep{sutton1999policy,konda1999actor,gu2024mimicking}, decision transformers \citep{chen2021decision}, and proximal or constrained updates \citep{schulman2017proximal,achiam2017constrained}, by making historical geometry an explicit reference for ongoing learning.

To turn this geometric reference into an executable update, we introduce \textbf{Policy Laplacian Trace (PLT)} (Fig.~\ref{fig:intro}). PLT retrieves historical conditional policies from comparable states or contexts to construct local experience graphs. A variational step couples a Wasserstein graph Dirichlet energy with a KL-proximal anchor to the task-driven update, yielding Laplacian-type corrections informed by multiple historical iterates. Learning shapes the map, while its evolving graph topology guides subsequent policy updates. We instantiate PLT in reinforcement learning and language modelling, using a scalable semantic-transport proxy for the latter. Experiments with PPO and MAPPO show gains in sample efficiency and final performance, while controlled language-model stress tests show improvements in robustness to contradictory evidence, long-range factual recall and few-shot adaptation. Our contributions are:

\begin{itemize}
    \item \textbf{A trajectory-map view of policy learning.}
    We formulate an experience-induced policy manifold hypothesis, treating historical policies as geometric landmarks for subsequent learning.

    \item \textbf{Policy Laplacian Trace.}
    We develop a history-conditioned operator combining Wasserstein graph regularisation with KL-proximal anchoring.

    \item \textbf{Theory and empirical evidence.}
    We analyse graph Dirichlet energies, their $p$-Dirichlet extension, and Laplacian-type and proximal interpretations. Experiments show smoother trajectories, improved RL sample efficiency, and gains in robustness, long-range recall and few-shot adaptation on controlled language-model tasks.
\end{itemize}

\section{Preliminaries}
\label{sec:prelim}
This section collects the optimal-transport preliminaries used throughout.  We treat a policy as a conditional measure $\pi_\theta(\cdot\mid x)\in\mathcal{P}_2(A)$ and compare policies via the $2$-Wasserstein geometry. Appendices~\ref{app:related_work} and~\ref{app:notation} provide related work and notation, respectively.

\begin{hypothesis}[Experience-induced Wasserstein policy geometry is learnable and behavior-relevant]
\label{assump:wpm}
Fix $x$ and equip $(\mathcal{A},d_{\mathcal{A}})$ with a task-semantic metric; let $\Lambda_x:=\{\pi_\theta(\cdot\mid x):\theta\in\Theta\}\subset\mathcal{P}_2(\mathcal{A})$ and denote by $\widetilde{\Lambda}_x\subset\Lambda_x$ the set of policies visited during training.
Assume $\widetilde{\Lambda}_x$ lies on a locally $d_x$-dimensional ($d_x\ll\dim\Theta$) bi-Lipschitz chart under $(\|\cdot\|_2,W_2)$ and is sampled densely enough along $\{\pi_{\theta_t}(\cdot\mid x)\}_t$ to consistently estimate $W_2$-$k$NN neighborhoods and graph-Laplacians from historical policies.
Moreover, rewards are Lipschitz in action, $|r(x,a)-r(x,a')|\le L_r d_{\mathcal{A}}(a,a')$ (optionally $W_1(P(\cdot\mid x,a),P(\cdot\mid x,a'))\le L_P d_{\mathcal{A}}(a,a')$), so for any $\pi,\pi'$,

\begin{equation}
\Big|\E_{a\sim \pi(\cdot\mid x)}[r(x,a)]-\E_{a\sim \pi'(\cdot\mid x)}[r(x,a)]\Big| \le L_r\, W_2\!\big(\pi(\cdot\mid x),\pi'(\cdot\mid x)\big). \label{eq:reward_lipschitz_w2}
\end{equation}

\end{hypothesis}

Appendix~\ref{app:manifold_diagnostics} reports diagnostics of low intrinsic dimension/spectral decay in policy snapshots and shows that \textsc{+PLT} reduces $W_2$ drift at comparable KL, supporting the geometry-mismatch motivation and Hypothesis~\ref{assump:wpm}.

Let $(A,d_A)$ be a Polish metric space, where $A \subset \mathbb{R}^m$ or a finite action set equipped with a cost matrix.
We write $\mathcal{P}_2(A)$ for the set of probability measures on $A$ with finite second moment, and $\mathcal{B}(A)$ for the Borel $\sigma$-algebra.
Given a measurable map $T : A \to A$ and a measure $\mu \in \mathcal{P}_2(A)$, the pushforward measure $T_\#\mu$ is defined by
\begin{equation}
\int_A \varphi(a)\, \mathrm d(T_\#\mu)(a)
=
\int_A \varphi(T(a))\, \mathrm d\mu(a),
\quad \forall \varphi\in L^\infty(A).
\label{eq:pushforward}
\end{equation}

For two measures $\mu, \nu \in \mathcal{P}_2(A)$, let $\Pi(\mu,\nu)$ denote the set of couplings on $A \times A$ with marginals $(\mu,\nu)$.
The $2$-Wasserstein distance is
\begin{equation}
W_2^2(\mu,\nu)
:=
\inf_{\pi\in\Pi(\mu,\nu)}
\int_{A\times A} d_A(a,a')^2\, \mathrm d\pi(a,a').
\label{eq:w2}
\end{equation}
In computation, we use an entropic-regularized variant:
\begin{equation}
W_{2,\varepsilon}^2(\mu,\nu) := \min_{\pi\in\Pi(\mu,\nu)} \int d_A(a,a')^2\, \mathrm d\pi(a,a') + \varepsilon\,\mathrm{KL}(\pi \,\|\, \mu\otimes\nu), \label{eq:entropic-ot}
\end{equation}
which admits efficient Sinkhorn-type solvers in discrete settings and stable sample-based approximations for $\varepsilon>0$.

Finally, any measures $\{\mu_i\}_{i=1}^k\subset\mathcal{P}_2(A)$ and weights $w\in\Delta^{k-1}$, an (entropic) Wasserstein barycenter is defined by
\begin{equation}
\mathrm{Bar}_\varepsilon(\{\mu_i,w_i\})
\in
\arg\min_{\mu\in\mathcal{P}_2(A)}
\sum_{i=1}^k w_i\, W_{2,\varepsilon}^2(\mu,\mu_i).
\label{eq:barycenter}
\end{equation}

\section{Policy Learning on Experience-Induced Wasserstein Manifolds}
Regardless of the learning paradigm (e.g., reinforcement learning or language modeling), we view policy learning as the evolution of conditional distributions,
\begin{equation}
x \ \mapsto\ \pi_\theta(\cdot \mid x)\ \in\ \mathcal{P}_2(\mathcal{A}).
\end{equation}
At iteration $t$, standard policy optimization performs a myopic one-step update
\begin{equation}
\label{eq:update_standard}
\pi_{\theta_{t+1}} = \mathcal{U}_t(\pi_{\theta_t}; \mathcal{T}),
\end{equation}
where $\mathcal{T}$ denotes a task-dependent operator, such as Bellman evaluation or a policy-gradient objective. Although parameter updates $\theta_{t+1}=\theta_t-\eta\nabla_\theta L_t$ treat each policy $\pi_{\theta_t}$ in isolation, the induced sequence $\{\pi_{\theta_t}\}_t$ traces a low-dimensional realizable manifold embedded in Wasserstein space. Ignoring this latent geometric structure, purely task-driven updates can induce distributionally jagged policy variations across neighboring states, thereby degrading stability and generalization. We propose to regularize policy learning by its own evolution: each update couples the task objective with Laplacian smoothing in distribution space, enforcing consistency with geometrically nearby historical policies. This leads to the \emph{Policy Laplacian Trace} (PLT) framework, whose components and learning procedure are detailed in the following sections.
\subsection{Policy Laplacian Trace}
To incorporate potentially valuable geometric information embedded in the policy manifold into conventional updates, we construct \emph{Policy Laplacian Trace} (PLT).

\begin{definition}[Policy Laplacian Trace]
\label{def:policy_laplacian_trace}
At optimisation iteration $t$, we log an evolution sample
\begin{equation}
\label{eq:memory_sample}
\mathcal{E}_t = (s_t,\pi_t,\xi_t),
\end{equation}
where $s_t$ is a visited state (or context), $\pi_t:=\pi_{\theta_t}(\cdot\mid s_t)\in\mathcal{P}_2(\mathcal{A})$ is the \emph{conditional policy distribution} at that input, and $\xi_t$ optionally encodes auxiliary local training signals (e.g., a low-dimensional summary of the advantage or gradient direction). The Policy Laplacian Trace (PLT) at step $t$ is the collection
\begin{equation}
    \mathcal{H}_t = \{\mathcal{E}_i\}_{i \le t},
\end{equation}
maintained with a fixed capacity (e.g., FIFO or similarity-based prioritization).
Crucially, PLT regularizes in the \emph{output} Wasserstein geometry, not in state space: the input $s$ is used only to retrieve comparable experience (define neighborhoods), while geometry is measured between the retrieved \emph{policy distributions} via $W_2$. Thus $\mathcal{H}_t$ is more than a replay buffer, it provides geometric landmarks in $(\mathcal{P}_2(\mathcal{A}),W_2)$ for policies conditioned on nearby inputs, inducing a local, time-varying geometry for the map $s\mapsto \pi(\cdot\mid s)$ and enabling Laplacian-style regularization in distribution space. 
\end{definition}

A standard policy optimisation (Eq.\ref{eq:update_standard}) with PLT is modified through a fusion operator $\mathcal{M}_t$:
\begin{equation}
\label{eq:mem_fuse}
\pi_{\theta_{t+1}}
=\mathcal{M}_t \{ \mathcal{U}_t(\pi_{\theta_t};\mathcal{T} ); \ \mathcal{H}_t\}.
\end{equation}

\subsection{Policy Laplacian Learning from Experience}
At each iteration, the PLT serves solely as a geometric operator: it is queried to construct a local policy graph, which in turn induces a Wasserstein–Dirichlet energy used to regularize the next update in distribution space. The specific three steps will be presented in following section.

\subsubsection{Policy Laplacian construction}
\label{sec:pltfe}
Given the current input/state $s_t$, an $s_t$-centered local experience graph could be constructed. We first retrieve similar past states $s_i$ from PLT $\mathcal{H}_t$ and select the top-$k$ neighbors to form the set $\mathcal{N}_k(s_t)$. The edge weights $w$ in the graph are then obtained by locally normalizing the affinities of these neighbors:
\begin{equation}
\label{eq:weight}
w_{tj}=\frac{\kappa(s_t,s_j)}{\sum_{i\in\mathcal{N}_k(s_t)}\kappa(s_t,s_i)},\qquad j\in\mathcal{N}_k(s_t).    
\end{equation}

where $\kappa$ is a similarity kernel $  \kappa:\mathcal{X}\times\mathcal{X}\to\mathbb{R}_+$,  
which could be instantiated with any task-specific similarity measure, for example: 
\begin{equation}
\kappa(s,s') = \exp\Big(-\frac{\|\phi(s)-\phi(s')\|^2}{\sigma^2}\Big) \text{ (RBF)} \qquad \text{or} \qquad \kappa(s,s') = \exp\Big(\frac{\phi(s)^\top \psi(s')}{\sqrt{d}}\Big) \text{ (Attention)}
\end{equation}
The $s_t$-centered graph is sparse, with a topology induced by experience similarity and edge weights that quantify neighbor relevance. By construction, the weights are nonnegative and sum to one (defining a convex combination), so that higher-similarity neighbors receive larger weights. Symmetry depends on the kernel: distance-based kernels typically produce symmetric graphs, whereas attention-based affinities are generally asymmetric, allowing for context-dependent matching.
\subsubsection{Wasserstein-Dirichlet fusion energy}
Building on the construction in the previous Section~\ref{sec:pltfe} and Eq.\ref{eq:entropic-ot}, to bridge the geometric view with an executable update, we define a local memory potential at iteration $t$ by
\begin{equation}
\label{eq:local_memory_potential}
\Phi_t(\pi_\theta)
\;\defeq\;
\frac{1}{2}\sum_{j\in\mathcal{N}(s_t)} w_{tj}\, W_{2,\varepsilon}^2\big(\pi_{\theta}(\cdot \mid s_t ), \pi_{\theta}(\cdot \mid s_j)\big),
\end{equation}
Geometrically, $\Phi_t$ acts as a local Wasserstein-Dirichlet energy on the neighborhood graph: its (Wasserstein) first variation induces a graph Laplacian force in $\mathcal{P}_2(\mathcal{A})$ that pulls the candidate policy toward a weighted barycentric configuration of nearby policies, thereby implementing Laplacian type smoothing directly in distribution space. Formally, the corresponding Wasserstein subgradient $\nabla_{W_2}\Phi_t(\pi)$ takes the form of a weighted aggregation of logarithmic transport directions from $\pi_{\theta}$ to its neighbors (Lemma~\ref{lem:wasserstein-graph-laplacian-formal}; Remark~\ref{rem:subgradient-entropic}) and is defined as:

\begin{equation}
\label{eq:phi_w2_grad}
\nabla_{W_2}\Phi_t(\pi_{\theta})\ \propto\ -\sum_{j\in\mathcal{N}(s_t)} w_{tj}\,\mathrm{Log}_{\pi_{\theta}}(\pi_{\theta}(\cdot \mid s_j)),
\end{equation}
where $\mathrm{Log}_{\pi_{\theta}}(\pi_{\theta}(\cdot \mid s_j)$ denotes the (entropic) Wasserstein log direction from $\pi_{\theta}(\cdot \mid s_t)$ to $\pi_{\theta}(\cdot \mid s_j)$. We then instantiate the abstract fusion operator $\mathcal{M}_t$ in Eq.\ref{eq:mem_fuse} by solving the proximal objective
\begin{equation}
\label{eq:plt_objective}
\pi_{\theta_{t+1}}
\;=\; \mathcal{M}_t\{
\arg\min_{\pi\in\mathcal{P}_2(\mathcal{A})}
\langle \hat g_t,\pi_{\theta_t}\rangle
\;,\;
\lambda\,\Phi_t(\pi_{\theta}) \},
\end{equation}
where $\lambda$ weights the geometry regularizer and $\hat g_t$ denotes a task-induced linear functional on $\mathcal{P}_2(\mathcal{A})$, which can be equivalently viewed as the myopic update $\mathcal{U}_t(\pi_\theta)$ in Eq.~\ref{eq:update_standard} (e.g., in RL, an empirical estimate of $-A_t(\cdot\mid s_t)$, so that $\langle \hat g_t, \pi_{\theta_t} \rangle$ recovers the standard policy-gradient surrogate).

The fusion process in Eq.~\ref{eq:plt_objective} can be
viewed as an implicit (proximal) time-discretization of a
composite geometric energy, yielding existence/uniqueness
and an energy descent guarantee under mild convexity
assumptions (Lemma~\ref{lem:wpo-proximal-flow-formal}).
See Fig.~\ref{fig:intro} for a visual intuition of the
geometry mismatch and PLT's geometric correction.  The
composite objective couples two geometrically distinct
terms: $\Phi_t$ provides Laplacian smoothing in $W_2$,
while KL bounds displacement from the task-leading
policy: $W_2$ governs direction, KL governs step size.
Neither alone suffices: without $\Phi_t$ one recovers
standard KL-proximal updates and the mismatch of
Section~\ref{sec:intro}; without KL the barycentric step
can overshoot.  Lemma~\ref{lem:wpo-proximal-flow-formal} establishes
well-posedness and composite energy descent under a KL
trust region, necessary conditions for the empirical
stability improvements in Section~\ref{sec:exp}.
Appendix~\ref{sec:ot_fuse} provides additional details on
efficient implementation.
\section{PLT Implementation}
Building on the previous section, we instantiate the Policy Laplacian Trace (PLT) as an experience-driven operator within concrete algorithms. We consider two canonical realizations of conditional policy learning: Proximal Policy Optimization (PPO) in reinforcement learning, and token-level policy learning in large language models on simple tasks. These settings are selected for clarity rather than generality. PLT is a framework-level construct that naturally generalizes to broader learning paradigms, enabling principled and systematic reuse of experience across domains. Pseudocode implementations are provided in Appendix~\ref{sec:Pseudocode}.

\subsection{RL/MDP Instantiation and Implementation Details}
We implement PLT Eq.~\ref{eq:plt_objective} in an \emph{amortized} manner: for each state $s$ sampled from the rollout buffer, we compute a conservative reference policy $\pi_{\mathrm{align}}(\cdot \mid s)$ as a tractable approximation to the local proximal solution, and use it as an anchor in the PPO surrogate objective \citep{sutton1998introduction, schulman2017proximal}. Given a MDP with PPO algorithm, an on-policy rollout buffer $\mathcal{B}$ of horizon $T$ under the behavior policy $\pi_{\theta_{\mathrm{old}}}$ is defined as
\begin{equation}
\label{eq:ppo_buffer}
\mathcal{B}=\Bigl\{(s_t,a_t,r_t,s_{t+1},\log\pi_{\theta_{\mathrm{old}}}(a_t\mid s_t),\widehat{A}_t)\Bigr\}_{t=1}^{T},
\end{equation}
where $s$ is state, $a$ is action, $r$ is reward and $\widehat{A}_t$ is advantage. The actor objective satisfies
\begin{equation}
\label{eq:ppo_update}
\mathcal{L}_{\mathrm{actor}}(\theta) = \mathbb{E}_{(s,a,\hat A)\sim\mathcal{B}} \Big[ \min\!\Big(\, \tfrac{\pi_{\theta}(a_i \mid s_i)}{\pi_{\theta_{\text{old}}}(a_i \mid s_i)}\,\hat A, \mathrm{clip}\big( \tfrac{\pi_{\theta}(a_i \mid s_i)}{\pi_{\theta_{\text{old}}}(a_i \mid s_i)},1-\epsilon,1+\epsilon\big)\,\hat A \Big) \Big]
\end{equation}

In parallel, we maintain a fixed capacity Policy Laplacian Trace $\mathcal{H}$ that logs state indexed local action distributions at each time step $t$,
\begin{equation}
\label{eq:trace_update}
\mathcal{H}\leftarrow \mathcal{H}\cup\{(z_t,\varphi_t)\},\
z_t=f_{\mathrm{enc}}(s_t),\ \varphi_t \defeq \pi_{\theta_{\mathrm{old}}}(\cdot\mid s_t),
\end{equation}
where $z_t$ is a retrieval key (state embedding) and $\varphi_t$ is a lightweight representation of the policy distribution at $s_t$. For continuous actions, we store diagonal Gaussian parameters $\varphi_t=(\mu_t,\log\sigma_t)$; for discrete actions, we store categorical probabilities or logits $\varphi_t=p_t$. 

Given a query state $s$ (e.g., from PPO minibatches), we compute its key $z=f_{\mathrm{enc}}(s)$ using the same encoder as the policy (e.g., the penultimate feature layer), and retrieve the top-$k$ trace indices $I(s)\subset\{1,\dots,|\mathcal{H}|\}$ under Euclidean or cosine distance in key space. Concretely, the Eq.\ref{eq:weight} is realized by a temperature-controlled normalized kernel for computing the retrieval weights $w$,
\begin{equation}
\label{eq:retrieval_weights}
w_i(s)
=\frac{\exp\!\left(-\|z-z_i\|^2/\tau\right)}{\sum_{j\in I(s)} \exp\!\left(-\|z-z_j\|^2/\tau\right)},
\ \sum_{i\in I(s)} w_i(s)=1,
\end{equation}
where $\tau$ is a temperature. Given neighbors $I(s)$ and weights $\{w_i(s)\}$, we form a state-conditioned historical reference $\pi_{\mathrm{hist}}(\cdot\mid s)$ with $\varphi \in H$: for discrete actions,
\begin{equation}
\label{eq:hist_discrete}
\pi_{\mathrm{hist}}(\cdot\mid s) \leftarrow \sum_{i\in I(s)} w_i(s)\,p_i,
\end{equation}
while for continuous actions we use a weighted Gaussian mixture
\begin{equation}
\label{eq:hist_continous}
\pi_{\mathrm{hist}}(\cdot\mid s) \leftarrow \sum_{i\in I(s)} w_i(s)\mathcal{N}(\mu_i,\sigma_i^2).
\end{equation}
We then compute a conservative Wasserstein alignment 
as a computable KL-regularized proximal application of the local memory potential $\Phi_t$ Eq.\ref{eq:local_memory_potential} by the objective
\begin{equation}
\label{eq:pi_align_obj}
\pi_{\mathrm{align}}(\cdot\mid s) \in \arg\min_{\pi\in\mathcal{P}_2(\mathcal{A})} \Bigl\{W_{2,\varepsilon}^2\bigl(\pi,\pi_{\mathrm{hist}}(\cdot\mid s)\bigr)+\rho\,\mathrm{KL}\bigl(\pi\|\pi_\theta(\cdot\mid s)\bigr)\Bigr\}
\end{equation}
About Eq~\ref{eq:pi_align_obj} design, we have make an ablation study for why we choose this deisgn in the Appendix~\ref{app:ablation_kernel}.
approximated via sample-based entropic OT: draw
$A=\{a_i\}_{i=1}^m\sim\pi_\theta(\cdot\mid s)$ and
$B=\{b_j\}_{j=1}^m\sim\pi_{\mathrm{hist}}(\cdot\mid s)$, set
$C_{ij}=\|a_i-b_j\|_2^2$, compute the Sinkhorn plan
\footnote{The cost is modest: $m$ is small (8--32), the
Sinkhorn kernel is precomputed once, and only 1--3 iterations
are needed per fusion step.  See Appendix~\ref{app:overhead}
for a full overhead analysis.},
\begin{equation}
\label{eq:sinkhorn_plan}
P^\star\in\arg\min_{P\in\mathcal{U}(u,v)}\langle C,P\rangle+\varepsilon H(P),\qquad u=v=\tfrac{1}{m}\mathbf{1},
\end{equation}
and take barycentric projections $\tilde a_i=\sum_j \bigl(P^\star_{ij}/\sum_{j'}P^\star_{ij'}\bigr)b_j$ followed by a conservative step
\begin{equation}
\label{eq:barycentric_step}
a_i^{\mathrm{align}}=(1-\alpha)a_i+\alpha \tilde a_i,\quad \alpha=\alpha(\rho)\ \ (\text{e.g. }\alpha=\tfrac{1}{1+\rho}),
\end{equation}
after which $\pi_{\mathrm{align}}(\cdot\mid s)$ is obtained by refitting the policy family to $\{a_i^{\mathrm{align}}\}_{i=1}^m$ (moment matching for Gaussians; direct entropic OT on categorical support for discrete actions).

We incorporate $\pi_{\mathrm{align}}$ into PPO as a conservative, geometry-aware anchor by optimizing the unified actor objective
\begin{equation}
\label{eq:ppo_with_align}
\mathcal{L}_{\mathrm{actor}}(\theta) = \mathbb{E}_{(s,a,\hat A)\sim\mathcal{B}} \Big[ \min\!\Big(\, \tfrac{\pi_{align}(a_i \mid s_i)}{\pi_{\theta_{\text{old}}}(a_i \mid s_i)}\,\hat A, \mathrm{clip}\big( \tfrac{\pi_{align}(a_i \mid s_i)}{\pi_{\theta_{\text{old}}}(a_i \mid s_i)},1-\epsilon,1+\epsilon\big)\,\hat A \Big) \Big]
\end{equation}
In all cases, $\pi_{\mathrm{align}}$ is computed from $\pi_{\theta}$ in Eq.\ref{eq:ppo_update} and the PLT $\mathcal{H}$ and is held fixed within each PPO update epoch, consistent with PPO's fixed-behavior-policy protocol.

To amortize OT cost, we precompute and cache $\pi_{\mathrm{align}}(\cdot\mid s)$ for all states in the rollout buffer $\mathcal{B}$ once per PPO iteration (or only for a subset of high-importance states, e.g., the top-quantile of $|\widehat A|$). When the trace is not yet sufficiently populated (early training) or retrieval is unreliable, we fall back to the identity anchor $\pi_{\mathrm{align}}=\pi_{\theta_{\mathrm{old}}}$. Per queried state, the dominant overhead is Sinkhorn on an $m\times m$ cost matrix, i.e., $\mathcal{O}(m^2 I)$ for $I$ Sinkhorn iterations, with small $m$ (e.g., $8$--$32$) sufficient in practice. Trace storage scales as $\mathcal{O}\!\big(M(d_z+d_\varphi)\big)$, where $d_z$ is the key dimension and $d_\varphi$ is the distribution-parameter dimension (Gaussian: $d_\varphi=2d_a$; categorical: $d_\varphi=|\mathcal{A}|$).

\subsection{LLM Instantiation and Implementation Details}

We view autoregressive LLM training as a policy-learning problem on a discrete
action space given by the vocabulary $\mathcal{V}$.

% \citep{radford2018improving}.
At training iteration $n$, we do not freeze the model parameters. For a prefix $x_{\le t}\in\mathcal{V}^t$ at position $t$, with vocabulary $\mathcal{V}=\{1,\dots,V\}$, the model parameterized by $\theta_n$ outputs a next-token distribution on the probability simplex $\Delta^{V-1}\subset\mathbb{R}^V$:
\begin{equation}
p_{n,t}^{\mathrm{out}} \defeq p_{\theta_n}(\cdot \mid x_{\le t}) \in \Delta^{V-1}, \quad h_{n,t} \defeq f_{\theta_n}(x_{\le t}) \in \mathbb{R}^{d_h}, \quad \Delta^{V-1} \defeq \Big\{ p \in \mathbb{R}_{\ge 0}^V : \sum_{v=1}^V p(v) = 1 \Big\}
\end{equation}
where $h_{n,t}$ denotes the contextual representation of the prefix (e.g., the Transformer hidden state).

To update $\theta_n$, the model is supervised with the ground-truth next token $y_t$ by minimizing the cross-entropy loss $\mathcal{L}_{\mathrm{CE}}$:
\begin{equation}
\label{eq:loss}
\mathcal{L}_{\mathrm{CE}}^{(n,t)}
= - \log p_{n,t}^{\mathrm{out}}(y_t).
\end{equation}
\subsubsection{Policy Laplacian Trace in LLM}
To implement Policy Laplacian Track (PLT), we construct position-conditioned memories $\mathcal{M}_\ell$:
\begin{equation}
\mathcal{M}_\ell \defeq \{\mathcal{E}_{n,\ell}\}_{n=1}^{N_{\mathrm{train}}},\qquad \ell=1,\dots,L_{\max},
\end{equation}
where $\ell$ indexes the token position and coincides with the current step
$t$ when retrieving memories and the PLT $\mathcal{E}_{n,\ell=t}$ is defined as: 
\begin{equation}
\mathcal{E}_{n,t} \defeq (h_{n,t},\, p_{n,t}^{\mathrm{out}},\, s_{n,t}),
\end{equation}
where $s_{n,t}$ is an uncertainty/difficulty signal such as surprisal $s_{n,t} \defeq -\log p_{n,t}^{\mathrm{out}}(y_t)$. 

To fuse PLT and update model given a query at position $\ell=t$ with $(h_{n,t},p_{n,t}^{\mathrm{out}})$, we retrieve a top-$k$ neighborhood $N_{n,t}\subseteq\mathcal{M}_\ell$ using a similarity score $\kappa(h_{n,t},h_i)$ (e.g., dot-product or cosine similarity), with softmax weights: 
\begin{equation}
w_i(h_{n,t})=\frac{\exp(\kappa(h_{n,t},h_i)/\tau_{\mathrm{ret}})}{\sum_{j\in N_{n,t}}\exp(\kappa(h_{n,t},h_j)/\tau_{\mathrm{ret}})},\ i\in N_{n,t},
\end{equation}
where $\tau_{\mathrm{ret}}>0$ is a retrieval temperature. The retrieved neighborhood induces a memory distribution:
\begin{equation}
p_{n,t}^{\mathrm{mem}} \defeq \sum_{i\in N_{n,t}} w_i(h_{n,t})\, q_i,
\end{equation}
where each $q_i \in \Delta^{V-1}$ is the next-token distribution stored in memory.

\textbf{Inner view: Fusion with proximal target and gated one-step operator.}$\quad$Computing the Wasserstein distance $W_2$ over a large vocabulary is computationally expensive due to the $V\times V$ cost matrix. 
To address this, we adopt a scalable semantic-transport proxy. 
Let $E \in \mathbb{R}^{V\times d_e}$ be the token embedding matrix with rows $e_a$, $a \in \mathcal{V}$. 
For any distribution $p \in \Delta^{V-1}$, we define the embedding mean
\begin{equation}
\mu(p) \defeq p^\top E \in \mathbb{R}^{d_e},
\end{equation}
and measure the semantic distance between two distributions $p$ and $q$ as
\begin{equation}
d_{\mathrm{sem}}(p,q) \defeq \|\mu(p) - \mu(q)\|_2^2.
\end{equation}
This reduces the $V\times V$ transport problem to $d_e$ dimensions while preserving the intuition of moving probability mass between semantic clusters.

Therefore PLT defines a proximal target for position $t$ as
\begin{equation}
p_{n,t}^\star \in \arg\min_{q\in\Delta^{V-1}} \big\{ \mathrm{KL}(q \| p_{n,t}^{\mathrm{out}}) + \lambda\, R(q; p_{n,t}^{\mathrm{mem}}) \big\}, \quad R(q; p_{n,t}^{\mathrm{mem}}) = \begin{cases} W_2^2(q, p_{n,t}^{\mathrm{mem}}), & \text{(ideal)} \\ \|\mu(q) - \mu(p_{n,t}^{\mathrm{mem}})\|_2^2, & \text{(scalable)} \end{cases}
\end{equation}
Here, the PLT target $p_{n,t}^\star$ can be interpreted as a proximal application of a local memory potential analogous to $\Phi_t$ Eq.\ref{eq:local_memory_potential}, where $R(q; p_{n,t}^{\mathrm{mem}})$ measures the deviation from the memory distribution, using either the exact Wasserstein distance or its scalable semantic approximation.

Building on this, the fusion is implemented by a single gated step:
\begin{equation}
\label{eq:plt_inner_onestep_n}
p_{n,t}^{\mathrm{PLT}} = (1-g_{n,t})\, p_{n,t}^{\mathrm{out}} + g_{n,t}\, p_{n,t}^{\mathrm{mem}}, \quad g_{n,t} = \sigma \Big( \mathrm{MLP}(h_{n,t}) - \alpha\, \|\mu(p_{n,t}^{\mathrm{out}}) - \mu(p_{n,t}^{\mathrm{mem}})\|_2^2 \Big)
\end{equation}
where $\mathrm{MLP}(h_{n,t})$ scores contextual reliability and the semantic displacement term suppresses fusion under large distributional shifts.  
The fusion is a tractable one-step approximation to $p_{n,t}^\star$, with $g_{n,t}$ controlling interpolation between the model output and memory-fused distribution.

% \paragraph{Outer view: operator-induced targets with hardness gating.}
\textbf{Outer view: operator-induced targets with hardness gating.}$\quad$At position $t$, PLT produces the inner-fused distribution $p_{n,t}^{\mathrm{PLT}}$ (e.g., via Eq.~\ref{eq:plt_inner_onestep_n}) and applies it selectively according to token difficulty.  
With surprisal $s_{n,t} \defeq -\log p_{n,t}^{\mathrm{out}}(y_t)$, define a hardness gate
\begin{equation}
\gamma_{n,t} \defeq \sigma\big(\beta(s_{n,t}-\tau_{\mathrm{hard}})\big) \in [0,1],
\end{equation}
where $\tau_{\mathrm{hard}}$ sets the hardness threshold and $\beta$ controls its sharpness, so easy tokens ($\gamma_{n,t}\approx 0$) remain unchanged, while hard tokens ($\gamma_{n,t}\approx 1$) trigger memory and geometry informed fusion. The final operator-induced output is
\begin{equation}
p_{n,t}^{\mathrm{final}} \defeq (1-\gamma_{n,t})\,p_{n,t}^{\mathrm{out}} + \gamma_{n,t}\,p_{n,t}^{\mathrm{PLT}} \in \Delta^{V-1}.
\end{equation}
Optionally, $\gamma_{n,t}$ (or $s_{n,t}$) can be detached to prevent the model from exploiting the gating during training.  
The parameters are then trained by minimizing the reformed cross-entropy loss: 
\begin{equation}
\mathcal{L}_{\mathrm{CE}}^{(n,t),\mathrm{PLT}} = - \log p_{n,t}^{\mathrm{final}}(y_t),
\end{equation}

\begin{figure*}[h]
    \centering
    \includegraphics[width=0.7\textwidth]{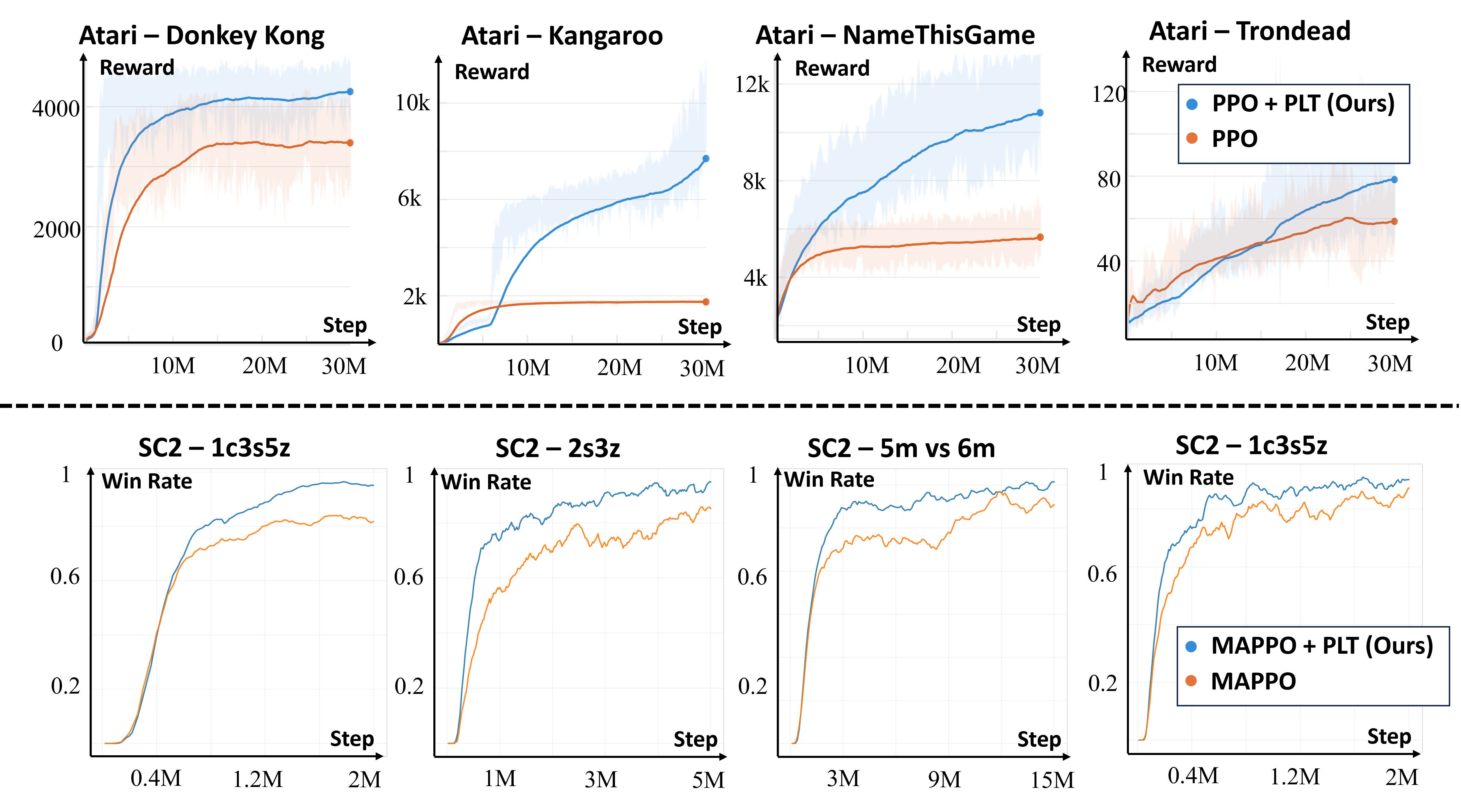}
    \caption{Learning Curves with PLT: PPO Cumulative Returns on Atari (top) and MAPPO Win Rates on StarCraft II (bottom)}
    \label{fig:result_ppo}
\end{figure*}

% helpers
\newcommand{\lossgain}[1]{\textcolor{textgreen}{\scriptsize #1}}  % lower-is-better improvements (negative deltas)

\begin{table}[htbp]
\centering
\small
\setlength{\tabcolsep}{5pt}
\caption{\textbf{PLT improves robustness across three settings.}
We report Base and +PLT for each metric.
\textcolor{textgreen}{Green} indicates improvement over Base: positive relative gains for accuracies, and negative relative drops for losses.
Full breakdowns are in Tables~\ref{tab:main_results}, \ref{tab:wplt_main_results}, and \ref{tab:few_shot_plt}.}
\label{tab:all_three}
\resizebox{\textwidth}{!}{%
\begin{tabular}{l c  cc cc  cc cc  cc cc}
\toprule
& & \multicolumn{4}{c}{\textbf{(I) Multi-Category Accuracy}}
& \multicolumn{4}{c}{\textbf{(II) Long-Range Factual Recall}}
& \multicolumn{4}{c}{\textbf{(III) Few-Shot New Categories}} \\
\cmidrule(lr){3-6}\cmidrule(lr){7-10}\cmidrule(lr){11-14}
\textbf{Model} & \textbf{Param.}
& \multicolumn{2}{c}{\textbf{General Acc} $\uparrow$}
& \multicolumn{2}{c}{\textbf{Retrieval Acc} $\uparrow$}
& \multicolumn{2}{c}{\textbf{Loss (Late)} $\downarrow$}
& \multicolumn{2}{c}{\textbf{Token Acc (W)} $\uparrow$}
& \multicolumn{2}{c}{\textbf{New Acc} $\uparrow$}
& \multicolumn{2}{c}{\textbf{Overall} $\uparrow$} \\
\cmidrule(lr){3-4}\cmidrule(lr){5-6}
\cmidrule(lr){7-8}\cmidrule(lr){9-10}
\cmidrule(lr){11-12}\cmidrule(lr){13-14}
& & Base & +PLT & Base & +PLT & Base & +PLT & Base & +PLT & Base & +PLT & Base & +PLT \\
\midrule
GPT-Nano  & 2.5M
& 8.38\% & \textbf{9.09\%}\gain{(+8.5\%)}
& 8.38\% & \textbf{10.62\%}\gain{(+26.7\%)}
& 1.58 & \textbf{1.01}\gain{(-36.1\%)}
& 56.9\% & \textbf{59.6\%}\gain{(+4.7\%)}
& 0.00\% & 0.00\%
& 70.00\% & 70.00\% \\

GPT-Micro & 5M
& 6.11\% & \textbf{10.39\%}\gain{(+70.0\%)}
& 7.02\% & \textbf{11.20\%}\gain{(+59.5\%)}
& 2.03 & \textbf{1.20}\gain{(-40.9\%)}
& 48.8\% & \textbf{51.8\%}\gain{(+6.1\%)}
& 10.78\% & \textbf{39.22\%}\gain{(+263.8\%)}
& 78.00\% & \textbf{85.00\%}\gain{(+9.0\%)} \\

GPT-Mini  & 10M
& 8.35\% & \textbf{10.15\%}\gain{(+21.6\%)}
& 9.71\% & \textbf{11.49\%}\gain{(+18.3\%)}
& 1.35 & \textbf{1.05}\gain{(-22.2\%)}
& 58.7\% & \textbf{59.3\%}\gain{(+1.0\%)}
& 13.86\% & \textbf{16.83\%}\gain{(+21.4\%)}
& 82.00\% & \textbf{83.00\%}\gain{(+1.2\%)} \\

Gopher & 44M
& 6.05\% & \textbf{11.00\%}\gain{(+81.8\%)}
& 7.10\% & \textbf{12.50\%}\gain{(+76.1\%)}
& 1.84 & \textbf{1.16}\gain{(-37.0\%)}
& 54.5\% & \textbf{58.0\%}\gain{(+6.4\%)}
& 0.97\% & \textbf{13.59\%}\gain{(+1301.0\%)}
& 85.00\% & \textbf{90.00\%}\gain{(+5.9\%)} \\

OpenAI-GPT & 117M
& 9.23\% & \textbf{10.22\%}\gain{(+10.7\%)}
& 10.53\% & \textbf{11.78\%}\gain{(+11.9\%)}
& 1.80 & \textbf{1.68}\gain{(-6.7\%)}
& 58.7\% & \textbf{60.0\%}\gain{(+2.2\%)}
& 0.00\% & \textbf{0.99\%}\gain{(+$\infty$\%)}
& 88.00\% & \textbf{93.00\%}\gain{(+5.7\%)} \\

GPT-2 & 124M
& 10.83\% & \textbf{12.20\%}\gain{(+12.7\%)}
& 12.32\% & \textbf{13.77\%}\gain{(+11.8\%)}
& 1.71 & \textbf{1.01}\gain{(-40.9\%)}
& 56.3\% & \textbf{59.7\%}\gain{(+6.0\%)}
& 2.13\% & \textbf{14.89\%}\gain{(+599.1\%)}
& 89.00\% & \textbf{90.00\%}\gain{(+1.1\%)} \\
\bottomrule
\end{tabular}%
}
\end{table}

\section{Experiments and Evaluation}

\label{sec:exp}
We evaluate Policy Laplacian Trace (PLT) in two representative
policy-learning settings: reinforcement learning and large language
models. Appendices~\ref{app:ablation_k}--\ref{app:geouseful} report
ablation studies on neighborhood size $k$, the alignment kernel,
and the contribution of PLT's Wasserstein--Laplacian structure.
We further extend the Long-Range Factual Recall evaluation to
Qwen3-4B, with performance results and computational overhead
reported in Appendices~\ref{app:qwen3_performance}
and~\ref{app:qwen3_overhead}, respectively.
Key hyperparameters and the experimental setup are provided in
Appendices~\ref{app:hyperparameter} and~\ref{setup}, respectively.
% using controlled stress tests to isolate failure modes predicted by the geometry-mismatch hypothesis, rather than aiming for broad benchmark. 
\subsection{PLT in RL}
The evaluation is conducted on Atari~\citep{mnih2013playing}, StarCraft~II~\citep{samvelyan2019starcraft}and Mujoco~\citep{todorov2012mujoco}, by following the Xuance protocol~\citep{liu2023xuance} with averaged over five random seeds (1, 22, 123, 321, 666). Results are shown in  Figure~\ref{fig:result_ppo}, Figure~\ref{fig:result_mappo} and Table~\ref{tab:mnemo_continuous_control} in Appendix~\ref{appendix_result}).

\textbf{Better Sample Efficiency.}$\quad$In the Atari game tasks shown in Figure~\ref{fig:result_ppo}, PPO with PLT achieves higher returns at earlier stages of training and reaches strong performance with fewer environment interaction steps, with the effect being most pronounced on Donkey Kong and Name This Game.

% \paragraph{Higher Final Performance.}
\textbf{Higher Final Performance.}$\quad$Figure~\ref{fig:result_ppo} also shows that RL with PLT consistently converges to higher performance across different environments. In particular, on StarCraft~II, MAPPO with PLT surpasses the baseline convergence bottleneck in all evaluated scenarios. On Atari, while PPO+\textsc{PLT} can be less sample-efficient early in a few games (e.g., Kangaroo and TronDead), it avoids premature convergence to suboptimal plateaus and later delivers clear gains. Furthermore, as shown in Table~\ref{tab:mnemo_continuous_control}, PPO+\textsc{PLT} also substantially improves performance on MuJoCo tasks.

\subsection{PLT in LLM}
We model LLMs as policies as conditional distribution learners and evaluate whether PLT’s experience-induced Wasserstein regularization improves \textbf{stability} \textbf{sample efficiency} beyond scaling via three stress tests:
\textbf{Counterfactual Trust} (fact--rumor/credibility shifts; \textit{General/Retrieval/Conflict/Official} Acc),
\textbf{Long-Range Factual Recall} (controlled overwrite at known query--evidence distances; targets-only \textit{Loss (Late)}, \textit{Move/Pass Acc}, \textit{Token Acc (W)}, \textit{NLL (Std)}),
and \textbf{Few-Shot Learning} (novel-class acquisition with base retention; \textit{Base/New/Overall} Acc).
Full dataset construction and protocols are in Appendix~\ref{sec:appendix_plt_llm}.
We match budgets/protocols between baselines and \textsc{+PLT} and report multi-seed statistics.
Because Table~\ref{tab:main_results} uses strict, conflict-heavy multi-way settings with non-trivial chance levels, we emphasize consistent \emph{lift} and cross-scale trends.
Under these controls, PLT consistently improves retrieval-conditioned decisions and robustness, indicating more stable long-range evidence integration beyond scaling (Table~\ref{tab:all_three}, Appendix~\ref{sec:appendix_experiments}).

\textbf{Counterfactual Trust Task.}$\quad$
Across scales, \textsc{+PLT} improves retrieval-conditioned decisions under counterfactual and credibility-shifted evidence, with the largest gains typically in \textit{Retrieval} accuracy and frequent improvements in \textit{Conflict/Official} accuracy (Table~\ref{tab:main_results}). This benchmark provides a controlled proxy for robustness to evidence shifts and contradictory retrieval.

\textbf{Long-Range Factual Recall.}$\quad$
In a controlled overwrite setting with explicit query--evidence distances and distractors, \textsc{+PLT} consistently reduces \textit{Loss (Late)} and improves far-distance recall while maintaining comparable (or better) calibration (\textit{NLL (Std)}; Table~\ref{tab:wplt_main_results}). These results isolate distance-driven degradation and are consistent with more stable long-range evidence integration.

\textbf{Few-Shot Learning.}$\quad$
Under base-class retention plus novel-class acquisition, \textsc{+PLT} increases \textit{New} accuracy while keeping \textit{Base} accuracy essentially unchanged (Table~\ref{tab:few_shot_plt}). This indicates improved sample efficiency for few-shot acquisition with reduced forgetting, complementing the retrieval- and long-context stress tests.

\section{Conclusion}
We present Policy Laplacian Trace (PLT), an evolving trajectory map that uses policy history to guide subsequent learning. Inspired by geometric measure theory, we model locally coherent histories as samples from an experience-induced, locally low-dimensional manifold in Wasserstein space. PLT organises relevant historical policies into local graphs, coupling a Wasserstein--Dirichlet potential with KL-proximal anchoring to produce Laplacian-type corrections to task-driven updates. This complements single-step trust regions with trajectory-level geometric regularisation. Experiments show gains in RL sample efficiency and final performance, alongside improvements in robustness, long-range recall and few-shot adaptation in controlled language-model stress tests. Effective regularisation relies on reliable historical neighbourhoods and task-relevant transport metrics. PLT thus connects policy evolution and geometric guidance: learning constructs the map, while the map guides subsequent updates.

\clearpage
\bibliography{iclr2027_conference}
\bibliographystyle{iclr2027_conference}

\clearpage
\appendix
\section{Related Work}
\label{app:related_work}
\textbf{Laplacian and manifold regularization.}$\quad$
Laplacian and manifold-regularization methods, manifold
regularization, label propagation, diffusion maps, smooth
functions on a data graph by minimising a graph Dirichlet energy,
yielding harmonic extensions that converge to the
Laplace-Beltrami operator under dense sampling
\citep{zhu2003semi,belkin2006manifold,greilhuber2023arnold,coifman2006diffusion,deidda2026graph}.
Nonlinear variants based on $p$-Dirichlet energies improve
boundary sensitivity in low-label regimes
\citep{slepcev2019analysis}.  These ideas have recently been
lifted to \emph{manifolds of probability measures}: endowing the
action space with a ground metric induces $2$-Wasserstein geometry
on $\mathcal{P}_2(\mathcal{A})$, which admits a Riemannian-like
structure via \emph{Otto calculus}, tangent vectors identify with
gradient fields, and Wasserstein gradient flows correspond to
continuity-type PDEs
\citep{ambrosio2005gradient,villani2008optimal,zhang2025gradient}.
\emph{Laplace learning in Wasserstein space}
\citep{oliver2025laplace,chow2019partial}
builds on this by treating measures as graph nodes, constructing
graphs via $W_2$, and establishing $\Gamma$-convergence of discrete
$p$-Dirichlet energies to continuous energies on Wasserstein
submanifolds.  All of this work, however, is offline: it
regularises static graphs for label or embedding smoothing, whereas
we treat the policy trajectory as a set of $W_2$ samples and
regularise iteratively during task-driven learning.

\textbf{Local optimization and Wasserstein geometry in ML.}$\quad$
Most policy learning reduces to first-order updates in Euclidean
parameter space, cross-entropy in supervised and sequence models,
policy gradient and actor--critic in RL---with geometry introduced
only locally via natural gradients, mirror descent, or KL-based
trust regions
\citep{amari1998natural,kakade2001natural,peyre2019computational,beck2003mirror,schulman2017proximal,schulman2015trust}.
This assumes small parameter or KL steps reflect the true scale of
policy change, but it ignores Wasserstein proximity: KL-controlled
updates can still produce large $W_2$ mass transport, notably for
multimodal, moving-support, or continuous-action policies
\citep{Bobkov1999ExponentialIA,von2005transport,villani2008optimal,xie2025mhc},
yielding oscillations, mode collapse, and out-of-distribution
behaviour.  OT and Wasserstein tools have been most influential in
generative and diffusion modelling
\citep{cuturi2013sinkhorn,de2021diffusion}; in RL and imitation
learning they typically appear as a distribution-matching loss,
reward signal, or occasional KL substitute for trust regions
\citep{dadashi2020primal,terpin2022trust,zhang2018policy,salim2020wasserstein,he2022wasserstein}.
These uses penalise marginal discrepancies.  Our method is
different: it treats the evolving policy sequence as geometric
samples and imposes a Dirichlet/Laplacian trace constraint via a
historical $W_2$ graph during training.

\section{Discussion}

PLT frames policy learning as geometric reduction in behavioral distribution
space. Although policies are parameterized in high dimensions, their behavioral
evolution often follows a small number of experience-coherent directions.
Historical policies can therefore act as Wasserstein landmarks for recovering a locally low-dimensional policy geometry, rather than merely as replay samples. This echoes the intuition of geometric reduction: redundant high-dimensional
degrees of freedom are quotiented away, while the effective dynamics are
described in a reduced space \citep{crooks2022symplectic}. Unlike classical reduction, however, PLT derives
this geometry from the training trajectory itself rather than from explicit
symmetries or conservation laws.

This compression is not automatic. Kakeya-type phenomena remind us that if
directions are sufficiently transverse across scales, low-dimensional
concentration may fail \citep{wang2025assouad}. Thus, PLT is most appropriate when policy evolution is
locally coherent and historical policies form reliable Wasserstein
neighborhoods. When trajectories are highly dispersed or the action metric does
not reflect task semantics, historical smoothing may be harmful. Future work
should therefore study diagnostics for trajectory compressibility, adaptive
criteria for accepting or rejecting history-based smoothing, and learned
transport metrics. Overall, PLT suggests a transport-geometric view of
behavioral compression: learning not only policies from experience, but also
the geometry of policy space induced by experience.

\newpage
\section{Notation}
\label{app:notation}

This appendix summarizes the main mathematical symbols used throughout the paper.
Unless otherwise stated, policies are interpreted as conditional probability
measures over the action space.

\begin{table}[H]
\centering
\small
\setlength{\tabcolsep}{5pt}
\caption{\textbf{General notation and Wasserstein preliminaries.}}
\label{tab:notation_general}
\resizebox{\textwidth}{!}{%
\begin{tabular}{lll}
\toprule
\textbf{Symbol} & \textbf{Meaning} & \textbf{Context} \\
\midrule
$\mathcal{S}$ & State/context space & RL or general policy learning \\
$x$ & Input, state, context, or prompt & General conditional policy input \\
$s, s_t$ & State/context at time or iteration $t$ & RL / PLT trace \\
$\mathcal{A}$ & Action space & Policy output space \\
$a, a'$ & Actions in $\mathcal{A}$ & Action-level transport \\
$d_{\mathcal{A}}(a,a')$ & Task-semantic ground metric on actions & Defines transport cost \\
$\theta\in\Theta\subset\mathbb{R}^d$ & Policy parameters & Parametric policy family \\
$\pi_\theta(\cdot\mid x)$ & Conditional policy distribution & Element of $\mathcal{P}_2(\mathcal{A})$ \\
$\mu,\nu$ & Generic probability measures & Optimal transport notation \\
$\mathcal{P}(\mathcal{A})$ & Probability measures on $\mathcal{A}$ & Distribution space \\
$\mathcal{P}_2(\mathcal{A})$ & Measures on $\mathcal{A}$ with finite second moment & Wasserstein space \\
$\Pi(\mu,\nu)$ & Couplings with marginals $\mu$ and $\nu$ & OT definition \\
$W_2(\mu,\nu)$ & $2$-Wasserstein distance & Policy transport metric \\
$W_{2,\varepsilon}(\mu,\nu)$ & Entropic-regularized Wasserstein distance & Sinkhorn approximation \\
$\varepsilon$ & Entropic OT regularization strength & Sinkhorn / OT fusion \\
$\KL(\mu\|\nu)$ & Kullback--Leibler divergence & Trust-region / proximal anchor \\
$T_{\#}\mu$ & Pushforward of $\mu$ under map $T$ & OT / measure transport \\
$\mathrm{Bar}_{\varepsilon}(\{\mu_i,w_i\})$ & Entropic Wasserstein barycenter & Local policy aggregation \\
$\E[\cdot]$ & Expectation & Reward / loss definitions \\
\bottomrule
\end{tabular}%
}
\end{table}

\begin{table}[H]
\centering
\small
\setlength{\tabcolsep}{5pt}
\caption{\textbf{Notation for experience-induced Wasserstein policy geometry and PLT.}}
\label{tab:notation_plt}
\resizebox{\textwidth}{!}{%
\begin{tabular}{lll}
\toprule
\textbf{Symbol} & \textbf{Meaning} & \textbf{Context} \\
\midrule
$\Lambda_x$ & Realizable policy set $\{\pi_\theta(\cdot\mid x):\theta\in\Theta\}$ & Policy manifold hypothesis \\
$\widetilde{\Lambda}_x$ & Subset of policies visited during training & Experience-induced geometry \\
$d_x$ & Local intrinsic dimension of $\widetilde{\Lambda}_x$ & Low-dimensional policy geometry \\
$L_r$ & Lipschitz constant of reward in action metric & Behavior relevance of $W_2$ \\
$L_P$ & Optional Lipschitz constant of transition kernel & MDP regularity \\
$\mathcal{E}_t$ & Evolution sample $(s_t,\pi_t,\xi_t)$ & PLT memory item \\
$\xi_t$ & Optional auxiliary signal, e.g., advantage or gradient summary & PLT trace \\
$\mathcal{H}_t$ & Policy Laplacian Trace $\{\mathcal{E}_i\}_{i\le t}$ & Historical policy trace \\
$\mathcal{U}_t$ & Base myopic policy update operator & Standard learner \\
$\mathcal{M}_t$ & PLT-induced fusion operator & History-aware update \\
$\mathcal{T}$ & Task operator, e.g., Bellman or policy-gradient objective & Learning objective \\
$\mathcal{N}_k(s_t)$ & Top-$k$ retrieved neighborhood of $s_t$ & Local policy graph \\
$k$ & Number of retrieved neighbors & PLT graph construction \\
$\kappa(s,s')$ & Similarity kernel between states/contexts & Retrieval weighting \\
$\phi(s),\psi(s)$ & State/context embeddings for similarity & RBF or attention kernel \\
$w_{tj}$ & Normalized edge weight from $s_t$ to neighbor $s_j$ & Local graph weights \\
$\Phi_t(\pi)$ & Local Wasserstein--Dirichlet memory potential & PLT geometric regularizer \\
$\nabla_{W_2}\Phi_t$ & Wasserstein first variation / gradient of $\Phi_t$ & Laplacian force \\
$\mathrm{Log}_{\pi}(\nu)$ & Wasserstein logarithm direction from $\pi$ to $\nu$ & OT tangent direction \\
$\hat g_t$ & Linearized task loss functional & Task-gradient drift \\
$\lambda$ & Weight of the geometry regularizer & PLT objective \\
$\eta$ & Proximal step size & Variational update \\
$\rho$ & KL anchoring weight in alignment objective & PPO implementation \\
\bottomrule
\end{tabular}%
}
\end{table}

\begin{table}[H]
\centering
\small
\setlength{\tabcolsep}{5pt}
\caption{\textbf{Notation for the RL/PPO instantiation of PLT.}}
\label{tab:notation_rl}
\resizebox{\textwidth}{!}{%
\begin{tabular}{lll}
\toprule
\textbf{Symbol} & \textbf{Meaning} & \textbf{Context} \\
\midrule
$\mathcal{B}$ & PPO rollout buffer & RL implementation \\
$T$ & Rollout horizon & PPO data collection \\
$(s_t,a_t,r_t,s_{t+1})$ & Transition tuple & MDP interaction \\
$r_t$ & Reward at time $t$ & RL objective \\
$\widehat A_t$ & Estimated advantage & PPO surrogate \\
$\pi_{\theta_{\mathrm{old}}}$ & Behavior policy used for rollout collection & PPO clipping \\
$\mathcal{L}_{\mathrm{actor}}$ & PPO actor objective & Policy optimization \\
$\epsilon$ & PPO clipping parameter & PPO surrogate \\
$f_{\mathrm{enc}}(s)$ & State encoder used for retrieval key & PLT memory retrieval \\
$z_t$ & Retrieval key $f_{\mathrm{enc}}(s_t)$ & PLT trace storage \\
$\varphi_t$ & Stored lightweight policy representation & Memory item \\
$d_\varphi$ & Dimension of stored policy representation & Complexity analysis \\
$p_i$ & Stored categorical policy vector & Discrete action case \\
$(\mu_i,\sigma_i)$ & Stored Gaussian policy parameters & Continuous action case \\
$I(s)$ & Retrieved neighbor index set for query state $s$ & PPO+PLT retrieval \\
$\tau$ & Retrieval temperature & Soft neighbor weighting \\
$\pi_{\mathrm{hist}}(\cdot\mid s)$ & Historical reference policy from retrieved neighbors & Local barycentric prior \\
$\pi_{\mathrm{align}}(\cdot\mid s)$ & Conservative Wasserstein-aligned reference policy & PPO+PLT anchor \\
$A=\{a_i\}_{i=1}^m$ & Samples from current policy & Sample-based OT \\
$B=\{b_j\}_{j=1}^m$ & Samples from historical policy & Sample-based OT \\
$C_{ij}$ & OT cost matrix entry $\|a_i-b_j\|_2^2$ & Sinkhorn fusion \\
$P^\star$ & Entropic OT / Sinkhorn transport plan & Barycentric projection \\
$m$ & Number of support points or particles & OT approximation \\
$I$ & Number of Sinkhorn iterations & Complexity analysis \\
$\alpha$ & Conservative barycentric interpolation weight & Alignment step \\
$M$ & PLT trace capacity & Memory complexity \\
$d_z$ & Retrieval-key dimension & Memory / retrieval complexity \\
$Q$ & Number of queried states using PLT fusion & Runtime complexity \\
\bottomrule
\end{tabular}%
}
\end{table}

\begin{table}[H]
\centering
\small
\setlength{\tabcolsep}{5pt}
\caption{\textbf{Notation for the LLM-as-policy instantiation and overhead analysis.}}
\label{tab:notation_llm}
\resizebox{\textwidth}{!}{%
\begin{tabular}{lll}
\toprule
\textbf{Symbol} & \textbf{Meaning} & \textbf{Context} \\
\midrule
$\mathcal{V}$ & Vocabulary / discrete action space & LLM-as-policy \\
$V$ & Vocabulary size $|\mathcal{V}|$ & Complexity analysis \\
$\Delta^{V-1}$ & Probability simplex over vocabulary tokens & Next-token policy space \\
$n$ & Training iteration index & LLM training \\
$t$ & Token position / time index & Sequence modeling \\
$x_{\le t}$ & Prefix up to position $t$ & Autoregressive policy input \\
$y_t$ & Ground-truth next token & Cross-entropy target \\
$p^{\mathrm{out}}_{n,t}$ & Model output distribution $p_{\theta_n}(\cdot\mid x_{\le t})$ & LLM policy \\
$h_{n,t}$ & Contextual hidden representation & Retrieval key \\
$d_h$ & Hidden-state dimension & Memory / retrieval complexity \\
$\mathcal{M}_{\ell}$ & Position-conditioned memory bank & LLM PLT memory \\
$L_{\max}$ & Maximum sequence length / number of positions & LLM memory organization \\
$s_{n,t}$ & Surprisal or difficulty signal $-\log p^{\mathrm{out}}_{n,t}(y_t)$ & Hardness gating \\
$\tau_{\mathrm{ret}}$ & Retrieval temperature & LLM memory retrieval \\
$q_i$ & Stored next-token distribution in memory & Memory item \\
$p^{\mathrm{mem}}_{n,t}$ & Memory-fused distribution from retrieved neighbors & Local policy prior \\
$E$ & Token embedding matrix & Semantic transport proxy \\
$e_a$ & Embedding of token $a$ & Vocabulary geometry \\
$d_e$ & Token embedding dimension & Semantic proxy \\
$\mu(p)$ & Embedding mean $p^\top E$ & Semantic transport representation \\
$d_{\mathrm{sem}}(p,q)$ & Semantic distance $\|\mu(p)-\mu(q)\|_2^2$ & Scalable OT proxy \\
$p^\star_{n,t}$ & Ideal proximal PLT target distribution & Variational interpretation \\
$R(q;p^{\mathrm{mem}})$ & Transport or semantic regularization term & LLM PLT objective \\
$g_{n,t}$ & Inner fusion gate & Output-memory interpolation \\
$\gamma_{n,t}$ & Hardness gate for applying PLT & Sparse token fusion \\
$\beta$ & Sharpness of hardness gate & Gating hyperparameter \\
$\tau_{\mathrm{hard}}$ & Hardness threshold & Gating hyperparameter \\
$p^{\mathrm{PLT}}_{n,t}$ & Inner PLT-fused distribution & LLM PLT output \\
$p^{\mathrm{final}}_{n,t}$ & Final output distribution after hardness gating & Training loss \\
$\mathcal{L}_{\mathrm{CE}}$ & Cross-entropy loss & Supervised LLM training \\
$B$ & Batch size & Complexity analysis \\
$N$ & Number of stored memory entries & LLM memory complexity \\
$d_{\mathrm{sem}}$ & Compressed semantic-policy dimension & LLM storage / fusion complexity \\
$Q$ & Number of tokens selected by hardness gate & Sparse PLT runtime \\
\bottomrule
\end{tabular}%
}
\end{table}

\begin{table}[H]
\centering
\small
\setlength{\tabcolsep}{5pt}
\caption{\textbf{Notation used in the theoretical analysis.}}
\label{tab:notation_theory}
\resizebox{\textwidth}{!}{%
\begin{tabular}{lll}
\toprule
\textbf{Symbol} & \textbf{Meaning} & \textbf{Context} \\
\midrule
$G_t=(V_t,E_t)$ & Experience-induced graph at time $t$ & Graph Laplacian analysis \\
$w_{ij}=w_{ji}$ & Symmetric nonnegative edge weight & Dirichlet energy \\
$\mathcal{S}_t=\{s_i\}_{i=1}^t$ & Visited or replay-buffer state set & Historical samples \\
$\pi_i$ & Shorthand for $\pi(\cdot\mid s_i)$ & Policy graph node \\
$\Lambda_s$ & Realizable policy set at state $s$ & Policy submanifold \\
$\ell_t(\mu)$ & Task-driven local loss functional & Proximal update \\
$F_{\#}\mu$ & Pushforward of $\mu$ under $F$ & Measure transport \\
$\mathrm{Id}$ & Identity map on $\mathcal{A}$ & Wasserstein logarithm \\
$T_{\mu\to\nu}$ & Optimal transport map from $\mu$ to $\nu$ & OT geometry \\
$T_\mu\mathcal{P}_2(\mathcal{A})$ & Wasserstein/Otto tangent space at $\mu$ & First-variation calculus \\
$L^2(\mu)$ & Square-integrable vector fields under $\mu$ & Tangent-space inner product \\
$\langle u,v\rangle_{L^2(\mu)}$ & $\int u(a)^\top v(a)\,d\mu(a)$ & Otto calculus \\
$\partial^{W_2}$ & Wasserstein subdifferential & Non-smooth / non-unique OT case \\
$E_{\mathrm{mem}}$ & Wasserstein graph Dirichlet energy & Laplacian smoothing \\
$E_{\mathrm{mem}}^{(p)}$ & $p$-Dirichlet graph energy & $p$-Laplacian analysis \\
$\mathrm{prox}_{\tau\Phi_t}^{W_2}$ & Wasserstein proximal operator & Stability / contraction proof \\
$\tau$ & Proximal flow step size & OT-Fuse / theory \\
\bottomrule
\end{tabular}%
}
\end{table}

\newpage

\section{OT-Fuse: Efficient Approximate Solver for Proximal Fusion}
\label{sec:ot_fuse}

Based on the Policy Laplacian learning concepts introduced in Section 4, we briefly present OT-FUSE, a lightweight routine that approximately solves this variational update using a small number of Sinkhorn iterations. After turns the patch into a Wasserstein--Dirichlet potential $\Phi_t(\pi)$ that penalizes geometric roughness relative to nearby historical policies. Then updates the current policy by solving the proximal fusion objective (Eq.~\ref{eq:plt_objective}), which couples the task signal with Laplacian-style smoothing in distribution space. 

Directly minimizing Eq.~\ref{eq:plt_objective} can be expensive because it combines a task functional, multiple Wasserstein terms, and a trust-region constraint in policy space. 
We therefore adopt a two-step approximation: first form a \emph{task-leading} policy $\tilde{\pi}_t$ by applying the base (myopic) update,
\begin{equation}
\label{eq:task_leading_policy}
\tilde{\pi}_t \;=\; \mathcal{U}_t(\pi_t;\mathcal{T}),
\end{equation}
and then fuse $\tilde{\pi}_t$ with the local geometric prior induced by $\mathcal{H}_t$. 
Concretely, we approximate Eq.~\ref{eq:plt_objective} by the anchored barycentric proximal problem
\begin{equation}
\label{eq:anchored_barycenter}
\pi_{t+1}
\;=\;
\arg\min_{\pi\in\mathcal{P}_2(\mathcal{A})}
\lambda\,\Phi_t(\pi)\;+\;\frac{1}{\eta}\,\mathrm{KL}(\pi\|\tilde{\pi}_t),
\end{equation}
where $\Phi_t(\pi)=\frac12\sum_{j\in\mathcal{N}_k(s_t)} w_{tj} W_{2,\varepsilon}^2(\pi,\pi_j)$.
Intuitively, Eq.~\eqref{eq:anchored_barycenter} moves the task-leading policy toward a local Wasserstein barycentric configuration of historical neighbors, while the KL term keeps the step conservative.

% \paragraph{OT-Fuse in discrete action spaces.}
The resulting OT-Fuse iteration admits a geometric optimization interpretation: it implements an explicit Euler step of the entropic Wasserstein gradient flow induced by $\Phi_t$, and provides a first-order approximation to the corresponding Wasserstein proximal point (Proposition~\ref{prop:wasserstein-proximal-refined}). Assume $\mathcal{A}=\{a_1,\dots,a_n\}$ with ground cost matrix $C\in\mathbb{R}_+^{n\times n}$, e.g., $C_{uv}=d_{\mathcal{A}}(a_u,a_v)^2$.
Let $K \defeq \exp(-C/\varepsilon)$ be the entropic OT kernel. For entropic OT, a coupling between a candidate $\pi$ and a neighbor $\pi_j$ takes the Sinkhorn form $P_j = \mathrm{diag}(u_j)\,K\,\mathrm{diag}(v_j)$ with marginals $P_j\mathbf{1}=\pi$ and $P_j^\top\mathbf{1}=\pi_j$. The anchored barycenter \eqref{eq:anchored_barycenter} can be approximated by a few iterations of a Sinkhorn-barycenter fixed point, warm-started from $\tilde{\pi}_t$.

\begin{algorithm}[htbp]
\caption{\textsc{OT-Fuse}: few-step entropic barycenter with KL anchor (discrete actions)}
\label{alg:ot-fuse}
\begin{algorithmic}[1]
\Require Anchor policy $\tilde{\pi}\in\Delta^n$, neighbors $\{\pi_j\}_{j=1}^k\subset\Delta^n$,
weights $w_j\ge0$ ($\sum_j w_j=1$), cost $C$, entropic $\varepsilon$, inner steps $L$, anchor exponent $\beta\in(0,1)$.
\Ensure Fused policy $\pi_{\text{fuse}}\in\Delta^n$
\State $K\leftarrow \exp(-C/\varepsilon)$; $\pi^{(0)}\leftarrow \tilde{\pi}$ \hfill\textit{// Sinkhorn kernel + init}
\For{$\ell=0,1,\dots,L-1$}
    \For{$j=1,\dots,k$}
        \State $v_j\leftarrow \pi_j \oslash (K^\top u_j)$;\quad $u_j\leftarrow \pi^{(\ell)} \oslash (K v_j)$
        \State $m_j \leftarrow K v_j$ \hfill\textit{// message to barycenter}
    \EndFor
    \State $\pi^{(\ell+1)} \leftarrow \Normalize\!\Big(\tilde{\pi}^{\beta}\odot \prod_{j=1}^k m_j^{(1-\beta)w_j}\Big)$
\EndFor
\State \Return $\pi_{\text{fuse}}\leftarrow \pi^{(L)}$
\end{algorithmic}
\end{algorithm}

Here $\odot$ and exponents are taken elementwise, $\oslash$ denotes elementwise division, and $\mathrm{Normalize}(\cdot)$ rescales a positive vector to sum to one. 
The parameter $\beta$ controls the strength of the KL anchor: larger $\beta$ keeps $\pi_{t+1}$ closer to $\tilde{\pi}_t$, while smaller $\beta$ increases geometric fusion.
In practice, $L$ can be very small (e.g., $L\in\{1,2,3\}$) with warm-started scalings, making \textsc{OT-Fuse} a lightweight drop-in solver.

% \paragraph{Geometric intuition and link to the variational update.}
\textsc{OT-Fuse} can be understood as a fast approximate proximal step toward a local Wasserstein barycenter induced by the neighborhood $\{\pi_j\}$. Viewed through the minimizing-movement perspective, Eq.~\ref{eq:anchored_barycenter} is an implicit (proximal) time discretization of a drift--diffusion dynamics on the policy manifold: the task step produces $\tilde{\pi}_t$ (drift), while the Dirichlet potential $\Phi_t$ induces Laplacian-style smoothing (diffusion) in $W_{2,\varepsilon}$ geometry. \textsc{OT-Fuse} implements this step approximately using entropic OT and a few Sinkhorn iterations.

\begin{algorithm}[htbp]
\caption{Policy Laplacian Trace (PLT): task update + Wasserstein Laplacian fusion}
\label{alg:plt-main}
\begin{algorithmic}[1]
\Require Stepsize $\eta$, geometry weight $\lambda$, mixed trust weight $\gamma$, entropic OT $\varepsilon$,
capacity $M$, $k$NN size $k$, similarity kernel $\kappa$, initial params $\theta_0$.
\State $\mathcal{H}\leftarrow\emptyset$; initialize policy $\pi_{\theta_0}$
\For{$t=0,1,2,\dots$}
    \State Observe context/state $s_t$; current policy $\pi_t\leftarrow\pi_{\theta_t}(\cdot\mid s_t)$
    \State Log trace item $\mathcal{E}_t\leftarrow(s_t,\pi_t,\xi_t)$ \textit{(optional $\xi_t$: advantage/grad summary)}
    \State $\mathcal{H}\leftarrow \textsc{Insert}(\mathcal{H},\mathcal{E}_t; M)$ \textit{(FIFO / similarity-prune)}
    \State Retrieve neighbors $\mathcal{N}\leftarrow \textsc{kNN}(s_t,\mathcal{H},\kappa,k)$; weights
    $w_j\propto \kappa(s_t,s_j)$ for $j\in\mathcal{N}$ (normalize to $\sum_j w_j=1$)
    \State Task-leading update (any base learner): $\tilde{\theta}_t\leftarrow \textsc{BaseUpdate}(\theta_t)$;
          $\tilde{\pi}_t\leftarrow\pi_{\tilde{\theta}_t}(\cdot\mid s_t)$
    \State Fuse in distribution space:
    \begin{equation}
      \pi_{t+1} \leftarrow 
      \begin{cases}
      \textsc{OT-Fuse}(\tilde{\pi}_t,\{\pi_j\}_{j\in\mathcal{N}},\{w_j\},\lambda,\varepsilon) & \mathcal{N}\neq\emptyset\\
      \tilde{\pi}_t & \mathcal{N}=\emptyset
      \end{cases}  
    \end{equation}

    \State Project back to parametric policy (distillation / projection):
    \begin{equation}
              \theta_{t+1}\leftarrow \arg\min_{\theta}\; D(\pi_{t+1}\,\|\,\pi_\theta(\cdot\mid s_t)),
      \quad D=KL+\frac{\gamma}{2}W_{2,\varepsilon}^2        
    \end{equation}
\EndFor
\end{algorithmic}
\end{algorithm}

\newpage
\section{Pseudocode for Applied PLT Algorithm}
\label{sec:Pseudocode}
\subsection{PPO + PLT}
\begin{algorithm}[H]
\caption{PPO with Policy Laplacian Trace}
\label{alg:plt_ppo}
\begin{algorithmic}[1]
\State \textbf{Hyper:} clip $\epsilon$, neighbors $k$, batch size $b$
\State Initialize policy $\pi_\theta$, PLT memory $\mathcal{H}$ (capacity $M$), Reply Buffer $\mathcal{B}$ (capacity $T$)
\For{step $t = 1,2,\dots$}
    \State Observe $s_t$, take $a_t\!\sim\!\pi_\theta(\cdot|s_t)$, receive $(r_t,s_{t+1})$; store $(s_t,a_t,r_t,s_{t+1},\log\pi_{\theta_{\rm old}}(a_t|s_t),\hat A_t)$ in $\mathcal{B}$
    \If{step $t \geq $ start learning step}
        \State Sampling $(s_i,a_i,r_i,s_{i+1},\log\pi_{\theta_{\rm old}}(a_i|s_i),\hat A_i)^b_{i=1}$ from $\mathcal{B}$ 
        \If{$|\mathcal{H}|<k$}
            \State $\pi_{\rm align}(\cdot|s)\leftarrow\pi_{\theta_{\rm old}}(\cdot|s)$ \Comment{fallback}
            \State \textbf{continue}
        \Else
            \State Retrieve $I(s_i)=\text{top-}k$ neighbors in $\mathcal{H}$ and compute $w_i(s_i)$ (cf.\ref{eq:retrieval_weights})
            \If{$\pi_\theta$ is discrete (categorical)}
                \State $\pi_{\rm hist}\leftarrow\sum_{i\in I(s_i)}w_i\,p_i$ (cf.\ref{eq:hist_discrete})
            \ElsIf{$\pi_\theta$ is continuous (gaussian)}
                \State $\pi_{\rm hist}\leftarrow\sum_{i\in I(s_i)}w_i\,\mathcal{N}(\mu_i,\sigma_i^2)$ (cf.\ref{eq:hist_continous})
                \State Estimate $\pi_{\rm align}$ through Sinkhorn plan and barycentric projection
                (cf.\ref{eq:pi_align_obj} $\sim$ cf.\ref{eq:barycentric_step})
            \EndIf
        \EndIf
        \State \textbf{Policy Update (cf.\ref{eq:ppo_with_align}):}
        \[
        \mathbb{E}_{(s,a,\hat A)\sim\mathcal{B}}
        \Big[
        \min\Big(
        \tfrac{\pi_{\rm align}(a|s)}{\pi_{\theta_{\rm old}}(a|s)}\hat A,\;
        \mathrm{clip}(\cdot,1\!\pm\!\epsilon)\hat A
        \Big)
        \Big]
        \]
        \State Update $\theta$ and Push $(s_t,\varphi_t \defeq \pi_{\theta_{\rm old}}(\cdot|s_t))$ into PLT $\mathcal{H}$
    \EndIf
\EndFor
\end{algorithmic}
\end{algorithm}

\newpage
\subsection{LLM + PLT}

\begin{algorithm}[H]
\caption{LLM Training with PLT}
\label{alg:plt_llm}
\begin{algorithmic}[1]
\State \textbf{Input:} dataset $\mathcal{D}$, parameters $\theta_0$, memory $\mathcal{M}\leftarrow\emptyset$,
min-memory $M_{\min}$, $k$NN size $k$, hardness threshold $\tau$, gates $\alpha,\beta$, step size $\eta$.
\For{$t=0,1,\dots,T$}
  \State Sample a minibatch $\{(x_b,y_b)\}_{b=1}^B \sim \mathcal{D}$.
  \State Compute logits $z_b=f_\theta(x_b)$ and output distributions $p^{\text{out}}_b=\mathrm{Softmax}(z_b)$.
  \For{$b=1,\dots,B$}
    \If{$|\mathcal{M}|\ge M_{\min}$}
      \State Retrieve $\mathcal{N}_k(x_b)=\{(h_i,p_i)\}$ by $k$NN over keys ($h_b$).
      \State Weights $w_i=\mathrm{Softmax}(\kappa(h_b,h_i))$ and memory barycenter
      $p^{\text{mem}}_b=\sum_{i\in\mathcal{N}_k} w_i\,\mathrm{stopgrad}(p_i)$.
      \State Fusion gate $g^{\text{fuse}}_b=\sigma\!\Big(\mathrm{MLP}(h_b)-\alpha\,d_{\text{OT}}(p^{\text{out}}_b,p^{\text{mem}}_b)\Big)$.
      \State Fused distribution (no gradient):
      $p^{\text{fuse}}_b=\mathrm{stopgrad}\!\big((1-g^{\text{fuse}}_b)p^{\text{out}}_b+g^{\text{fuse}}_b p^{\text{mem}}_b\big)$.
    \Else
      \State $p^{\text{fuse}}_b\leftarrow \mathrm{stopgrad}(p^{\text{out}}_b)$.
    \EndIf
    \State Surprisal $s_b=-\log p^{\text{out}}_b(y_b)$ and hardness gate $\gamma_b=\sigma(\beta(s_b-\tau))$.
    \State Geometry-aware target $\pi^{\text{target}}_b=(1-\gamma_b)\,\mathrm{stopgrad}(p^{\text{out}}_b)+\gamma_b\,p^{\text{fuse}}_b$.
  \EndFor
  \State Optimize with supervised CE plus distributional regularization:
  \[
    \mathcal{L}(\theta)=\frac1B\sum_{b=1}^B \Big(
    \underbrace{-\log p^{\text{out}}_b(y_b)}_{\text{CE to labels}}
    \;+\;
    \lambda\,\underbrace{H(\pi^{\text{target}}_b,\,p^{\text{out}}_b)}_{\text{PLT distillation}}
    \Big),
  \]
  \State $\theta_{t+1}\leftarrow \theta_t-\eta\nabla_\theta \mathcal{L}(\theta)$.
  \State Log experience: $\mathcal{M}\leftarrow \mathcal{M}\cup \{(\mathrm{stopgrad}(h_b),\,\mathrm{stopgrad}(p^{\text{out}}_b))\}_{b=1}^B$.
\EndFor
\end{algorithmic}
\end{algorithm}

\newpage
\section{More Experiment}
\label{appendix_result}

\subsection{Hyperparameter}
\label{app:hyperparameter}
\begin{table}[htbp]
\centering
\small
\setlength{\tabcolsep}{6pt}
\caption{\textbf{Key hyperparameters for W2/PLT.} We defer full training settings to Appendix~\ref{app:hyperparameter}.}
\label{tab:w2_hparams}
\begin{tabular}{l l c p{6.2cm}}
\toprule
\textbf{Module} & \textbf{Hyperparameter} & \textbf{Value} & \textbf{Description} \\
\midrule
LLM & memory\_size & 20000 & Memory buffer capacity \\
LLM & $\lambda_{W_2}$ & 1.0 & Weight of the internal $W_2$ loss \\
LLM & inner\_loss\_max\_weight & 0.1 & Maximum contribution of the inner loss \\
LLM & sinkhorn\_reg ($\varepsilon$) & 0.02 & Entropic Sinkhorn regularization strength \\
LLM & memory\_warmup\_steps & 2000 & Steps before activating memory \\
\midrule
RL & horizon $\times$ parallel\_envs & $128 \times 40$ & Rollout buffer size \\
RL & ot\_bank\_capacity & 100 & OT memory bank capacity \\
RL & ot\_update\_freq & 5 & OT update frequency (iterations) \\
RL & clip\_range & 0.2 & PPO clipping range \\
RL & $\gamma$, $\lambda_{\mathrm{GAE}}$ & 0.99, 0.95 & Discount factor and GAE coefficient \\
\bottomrule
\end{tabular}
\end{table}

\subsection{More Experiment Results}
\begin{figure*}[htbp]
    \centering
    \includegraphics[width=0.9\textwidth]{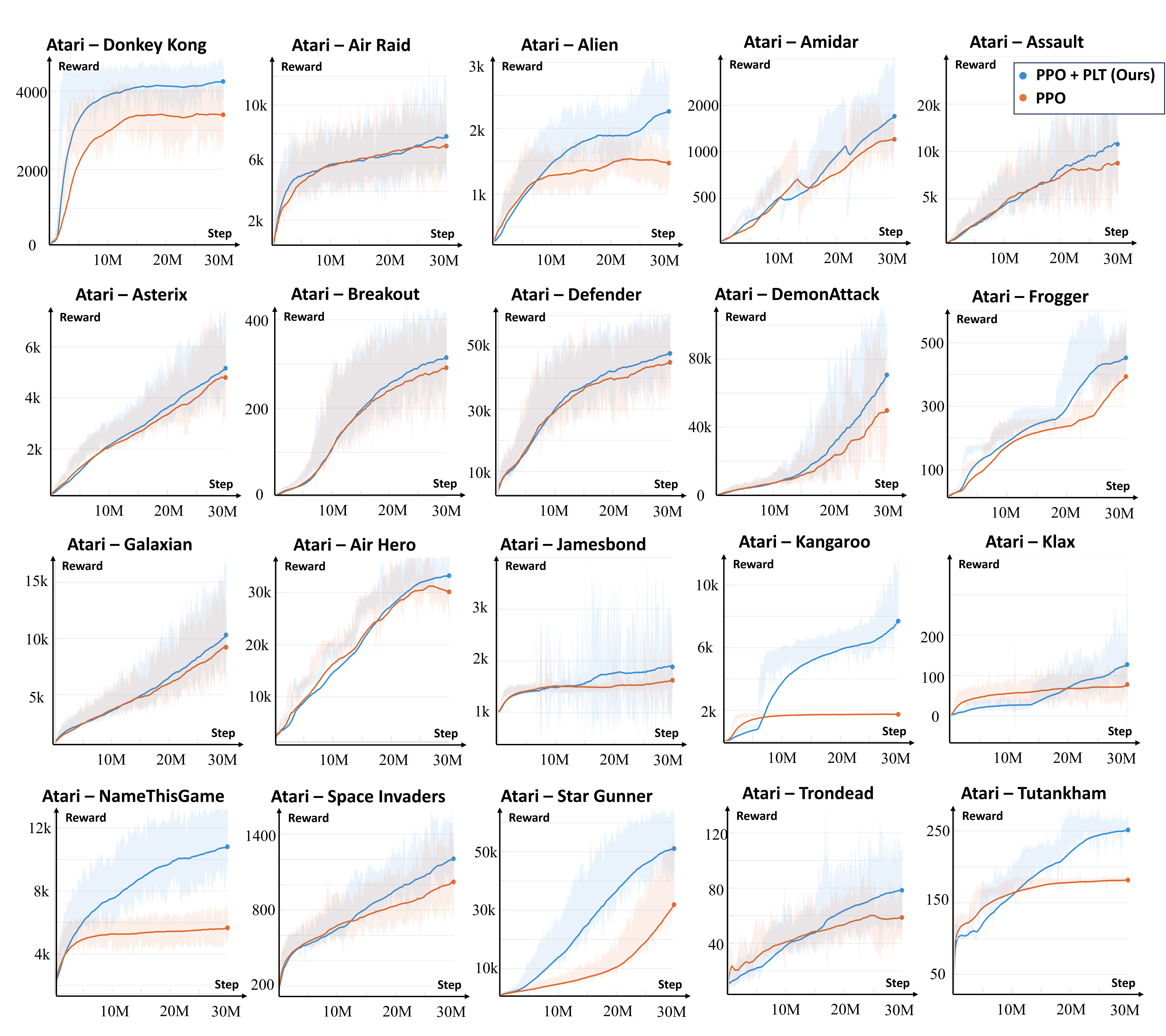}
    \caption{Learning curves with PLT compare with PPO baseline cumulative returns on Atari Games.}
    \label{fig:result_mappo}
\end{figure*}

\begin{table}[htbp]
\centering
\small
\setlength{\tabcolsep}{6pt}
\caption{\textbf{Continuous-control results with PPO+\textsc{Mnemo}.}
We report episodic return as mean $\pm$ standard deviation after $2$M environment steps. Higher is better. 
\textcolor{textgreen}{Green} indicates relative improvement over PPO, computed as 
$(\textsc{Mnemo}-\text{PPO})/|\text{PPO}|$.}
\label{tab:mnemo_continuous_control}
\resizebox{\textwidth}{!}{%
\begin{tabular}{lcc}
\toprule
\textbf{Environment} & \textbf{PPO} & \textbf{PPO+\textsc{PLT}} \\
\midrule
\multicolumn{3}{l}{\textit{MuJoCo tasks (2M steps)}} \\
Walker2d 
& $3209.14 \pm 1374.56$ 
& \best{$4586.33 \pm 2110.27$}\gain{(+42.9\%)} \\

Reacher 
& $-5.52 \pm 0.58$ 
& \best{$-5.26 \pm 1.53$}\gain{(+4.7\%)} \\

Swimmer 
& $92.29 \pm 0.87$ 
& \best{$111.10 \pm 5.88$}\gain{(+20.4\%)} \\

HalfCheetah 
& $5052.39 \pm 1999.43$ 
& \best{$6659.97 \pm 1316.39$}\gain{(+31.8\%)} \\

HumanoidStandup 
& $58355.59 \pm 2351.22$ 
& \breakthrough{$117143.71 \pm 48593.62$}\gain{(+100.7\%)} \\

Humanoid 
& $311.98 \pm 28.98$ 
& \best{$444.68 \pm 62.63$}\gain{(+42.5\%)} \\

Ant 
& $2250.26 \pm 270.81$ 
& \best{$2667.34 \pm 297.72$}\gain{(+18.5\%)} \\

Hopper 
& $1851.90 \pm 1522.27$ 
& \best{$2378.05 \pm 862.16$}\gain{(+28.4\%)} \\

\midrule
\multicolumn{3}{l}{\textit{Box2D tasks (2M steps)}} \\
BipedalWalker 
& $95.27 \pm 78.52$ 
& \breakthrough{$264.86 \pm 36.13$}\gain{(+178.0\%)} \\

\bottomrule
\end{tabular}%
}
\end{table}

\begin{table}[htbp]
\centering
\caption{\textbf{Comprehensive Performance Analysis.} ``+ PLT.'' denotes our Wasserstein method. \textbf{Bold} indicates the best performance in each category. \textcolor{textgreen}{Green values} represent significant gains over the baseline, and \colorbox{highlightgreen}{shaded cells} highlight key zero-to-one breakthroughs.}
\label{tab:main_results}
\resizebox{\textwidth}{!}{%
\begin{tabular}{l c cc cc cc cc}
\toprule
\multirow{2}{*}{\textbf{Model}} & \multirow{2}{*}{\textbf{Param.}} & \multicolumn{2}{c}{\textbf{General Acc.}} & \multicolumn{2}{c}{\textbf{Retrieval Acc.}} & \multicolumn{2}{c}{\textbf{Official Acc.}} & \multicolumn{2}{c}{\textbf{Conflict Acc.}} \\
\cmidrule(lr){3-4} \cmidrule(lr){5-6} \cmidrule(lr){7-8} \cmidrule(lr){9-10}
 &  & Base & + PLT. & Base & + PLT. & Base & + PLT. & Base & + PLT. \\
\midrule
GPT-Nano    & 2.5M
& 8.38\% & \best{9.09\%} \gain{(+8.5\%)}
& 8.38\% & \best{10.62\%} \gain{(+26.7\%)}
& 0.0\%  & \breakthrough{20.0\%} \gain{(+$\infty$\%)}
& 10.53\% & 10.53\% \\

GPT-Micro   & 5M
& 6.11\% & \best{10.39\%} \gain{(+70.0\%)}
& 7.02\% & \best{11.20\%} \gain{(+59.5\%)}
& 0.0\%  & 0.0\%
& 6.98\% & \breakthrough{11.26\%} \gain{(+61.3\%)} \\

GPT-Mini    & 10M
& 8.35\% & \best{10.15\%} \gain{(+21.6\%)}
& 9.71\% & \best{11.49\%} \gain{(+18.3\%)}
& 0.0\%  & 0.0\%
& 10.00\% & \best{11.22\%} \gain{(+12.2\%)} \\

Gopher      & 44M
& 6.05\% & \best{11.00\%} \gain{(+81.8\%)}
& 7.10\% & \best{12.50\%} \gain{(+76.1\%)}
& 0.0\%  & 0.0\%
& 7.28\% & \breakthrough{12.23\%} \gain{(+68.0\%)} \\

OpenAI-GPT  & 117M
& 9.23\% & \best{10.22\%} \gain{(+10.7\%)}
& 10.53\% & \best{11.78\%} \gain{(+11.9\%)}
& 0.0\%  & \breakthrough{12.5\%} \gain{(+$\infty$\%)}
& 10.61\% & \best{12.86\%} \gain{(+21.2\%)} \\

GPT2        & 124M
& 10.83\% & \best{12.20\%} \gain{(+12.7\%)}
& 12.32\% & \best{13.77\%} \gain{(+11.8\%)}
& 0.0\%   & 0.0\%
& 8.79\%  & \breakthrough{13.11\%} \gain{(+49.1\%)} \\

GPT2-Medium & 355M
& 11.28\% & 11.28\%
& 12.00\% & \best{12.65\%} \gain{(+5.4\%)}
& 0.0\%   & \breakthrough{25.0\%} \gain{(+$\infty$\%)}
& \best{11.89\%} & 10.64\% \\

GPT2-Large  & 774M
& 11.26\% & \best{15.82\%} \gain{(+40.5\%)}
& 10.00\% & \breakthrough{18.18\%} \gain{(+81.8\%)}
& 40.0\%  & \best{40.0\%}
& 8.33\%  & \breakthrough{17.06\%} \gain{(+104.8\%)} \\
\bottomrule
\end{tabular}%
}
\end{table}

\begin{table}[H]
\centering
\small
\setlength{\tabcolsep}{4pt}
\caption{\textbf{Training \& Long-Context Bucket Performance.}
``+PLT'' denotes our Policy Laplacian Trace variant.
\textbf{Bold} indicates the better result within each metric (higher is better for accuracies; lower is better for loss/NLL).
\textcolor{textgreen}{Green} denotes improvements over baseline.}
\label{tab:wplt_main_results}
\resizebox{\textwidth}{!}{%
\begin{tabular}{l cc cc cc cc cc}
\toprule
& \multicolumn{2}{c}{\textbf{Loss (Late)} $\downarrow$}
& \multicolumn{2}{c}{\textbf{Move Acc} $\uparrow$}
& \multicolumn{2}{c}{\textbf{Pass. Acc} $\uparrow$}
& \multicolumn{2}{c}{\textbf{Token Acc (W)} $\uparrow$}
& \multicolumn{2}{c}{\textbf{NLL} $\downarrow$ (Std)} \\
\cmidrule(lr){2-3}\cmidrule(lr){4-5}\cmidrule(lr){6-7}\cmidrule(lr){8-9}\cmidrule(lr){10-11}
\textbf{Model} & Base & +PLT & Base & +PLT & Base & +PLT & Base & +PLT & Base & +PLT \\
\midrule
Gopher
& 1.84 & \textbf{\textcolor{textgreen}{1.16}}
& 45.6\% & \textbf{\textcolor{textgreen}{46.6\%}}
& 32.4\% & \textbf{\textcolor{textgreen}{34.0\%}}
& 54.5\% & \textbf{\textcolor{textgreen}{58.0\%}}
& 2.87 (\textemdash) & \textbf{\textcolor{textgreen}{2.81 (1.83)}} \\

GPT-Nano
& 1.58 & \textbf{\textcolor{textgreen}{1.01}}
& 34.1\% & \textbf{\textcolor{textgreen}{34.6\%}}
& 41.8\% & \textbf{\textcolor{textgreen}{42.7\%}}
& 56.9\% & \textbf{\textcolor{textgreen}{59.6\%}}
& 2.96 (\textemdash) & \textbf{\textcolor{textgreen}{2.81 (1.90)}} \\

GPT-Micro
& 2.03 & \textbf{\textcolor{textgreen}{1.20}}
& 48.8\% & \textbf{\textcolor{textgreen}{49.3\%}}
& 13.2\% & \textbf{\textcolor{textgreen}{22.5\%}}
& 48.8\% & \textbf{\textcolor{textgreen}{51.8\%}}
& 3.19 (\textemdash) & \textbf{\textcolor{textgreen}{2.97 (1.82)}} \\

GPT-Mini
& 1.35 & \textbf{\textcolor{textgreen}{1.05}}
& 46.1\% & \textbf{\textcolor{textgreen}{47.7\%}}
& 35.7\% & \textbf{\textcolor{textgreen}{40.5\%}}
& 58.7\% & \textbf{\textcolor{textgreen}{59.3\%}}
& 2.56 (\textemdash) & \textbf{\textcolor{textgreen}{2.44 (1.68)}} \\

OpenAI GPT
& 1.80 & \textbf{\textcolor{textgreen}{1.68}}
& 45.2\% & \textbf{\textcolor{textgreen}{47.9\%}}
& 33.8\% & \textbf{\textcolor{textgreen}{40.7\%}}
& 58.7\% & \textbf{\textcolor{textgreen}{60.0\%}}
& 2.80 (\textemdash) & \textbf{\textcolor{textgreen}{2.71 (2.00)}} \\

GPT-2
& 1.71 & \textbf{\textcolor{textgreen}{1.01}}
& 41.8\% & \textbf{\textcolor{textgreen}{43.9\%}}
& 30.4\% & \textbf{\textcolor{textgreen}{32.3\%}}
& 56.3\% & \textbf{\textcolor{textgreen}{59.7\%}}
& 2.92 (\textemdash) & \textbf{\textcolor{textgreen}{2.58 (1.86)}} \\

GPT-2 Medium
& 1.70 & \textbf{\textcolor{textgreen}{1.23}}
& 40.6\% & \textbf{\textcolor{textgreen}{42.5\%}}
& 37.8\% & \textbf{\textcolor{textgreen}{42.8\%}}
& 54.6\% & \textbf{\textcolor{textgreen}{55.8\%}}
& 2.90 (\textemdash) & \textbf{\textcolor{textgreen}{2.58 (1.86)}} \\
\bottomrule
\end{tabular}%
}
\end{table}
\begin{table}[htbp]
\centering
\caption{\textbf{Policy Laplacian Trace (PLT) Enhanced Few-Shot Learning.}
\textbf{+PLT} denotes our Wasserstein memory method with Policy Laplacian Trace.
\textbf{Bold} indicates the best performance within each row.
\textcolor{textgreen}{Green values} denote absolute improvements over baseline,
\colorbox{highlightgreen}{green shading} highlights significant few-shot gains.}
\label{tab:few_shot_plt}
\resizebox{\textwidth}{!}{%
\begin{tabular}{l c cccc cccc}
\toprule
\multirow{2}{*}{\textbf{Model}} &
\multirow{2}{*}{\textbf{Param.}} &
\multicolumn{2}{c}{\textbf{Base Categories}} &
\multicolumn{2}{c}{\textbf{Few-Shot (New Cat.)}} &
\multicolumn{2}{c}{\textbf{Overall}} &
\multicolumn{2}{c}{\textbf{Few-Shot Gain}} \\
\cmidrule(lr){3-4} \cmidrule(lr){5-6} \cmidrule(lr){7-8} \cmidrule(lr){9-10}
& & Baseline & +PLT & Baseline & +PLT & Baseline & +PLT & Abs. $\Delta$ & Rel. \\
\midrule

% \textbf{Micro-Scale} & & & & & & & & & \\
GPT-Micro & 5M & 1.0000 & 1.0000 & 0.1078 & \colorbox{highlightgreen}{\textbf{0.3922}} & 0.78 & \textbf{0.85} & \textcolor{textgreen}{+0.2844} & $\times$3.64 \\
GPT-Nano & 2.5M & 1.0000 & 1.0000 & 0.0000 & 0.0000 & 0.70 & 0.70 & 0.0000 & -- \\

% \textbf{Small-Scale} & & & & & & & & & \\
GPT-Mini & 10M & 1.0000 & 1.0000 & 0.1386 & \textbf{0.1683} & 0.82 & \textbf{0.83} & \textcolor{textgreen}{+0.0297} & $\times$1.21 \\
Gopher-44M & 44M & 0.9794 & \textbf{1.0000} & 0.0097 & \colorbox{highlightgreen}{\textbf{0.1359}} & 0.85 & \textbf{0.90} & \textcolor{textgreen}{+0.1262} & $\times$14.0 \\

% \textbf{Medium-Scale} & & & & & & & & & \\
OpenAI-GPT & 117M & 0.9697 & \textbf{1.0000} & 0.0000 & \colorbox{highlightgreen}{\textbf{0.0099}} & 0.88 & \textbf{0.93} & \textcolor{textgreen}{+0.0099} & $\infty$ \\
GPT-2 & 124M & 0.9906 & 0.9906 & 0.0213 & \colorbox{highlightgreen}{\textbf{0.1489}} & 0.89 & \textbf{0.90} & \textcolor{textgreen}{+0.1276} & $\times$6.99 \\

% \textbf{Large-Scale} & & & & & & & & & \\
GPT-2-Medium & 355M & 0.9794 & \textbf{1.0000} & 0.0000 & 0.0000 & 0.90 & \textbf{0.93} & 0.0000 & -- \\
GPT-2-Large & 774M & 1.0000 & 0.9703 & 0.0000 & \colorbox{highlightgreen}{\textbf{0.0101}} & 0.91 & 0.87 & \textcolor{textgreen}{+0.0101} & $\infty$ \\
\bottomrule
\end{tabular}%
}
\end{table}

\subsection{Ablation on neighborhood size \texorpdfstring{$k$}{k}}
\label{app:ablation_k}

\begin{figure}[t]
    \centering
    \includegraphics[width=0.95\linewidth]{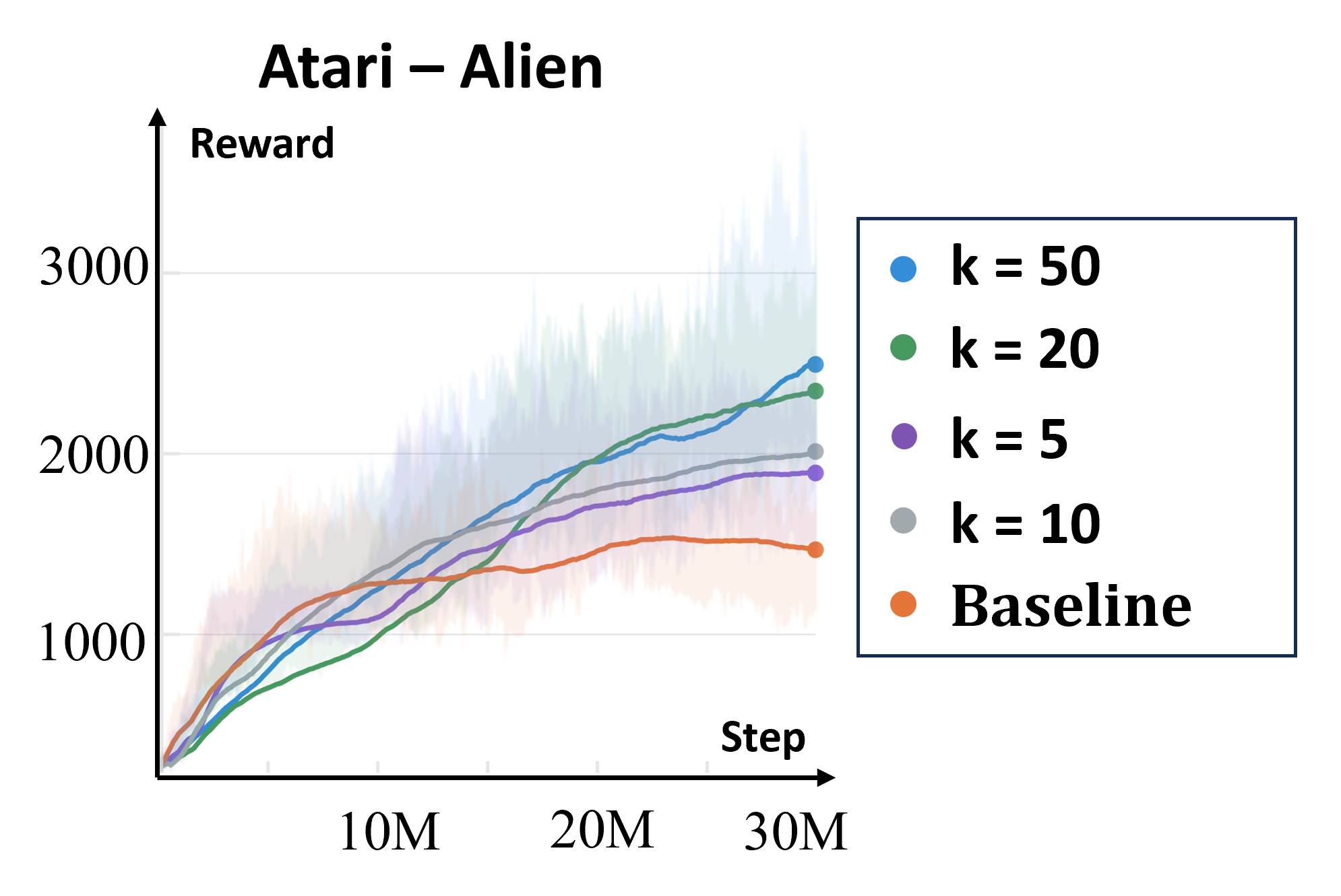}
    \caption{Ablation on the neighborhood size $k$ on \textsc{Atari Alien}. Curves show mean evaluation return over training steps; shaded areas indicate variability across seeds.}
    \label{fig:ablation_k_alien}
\end{figure}

We study the sensitivity of our method to the neighborhood size $k$ used for retrieving historical policies / constructing local neighborhood relations in Wasserstein space. Figure~\ref{fig:ablation_k_alien} reports results on \textsc{Atari Alien} with $k \in \{5,10,20,50\}$. Overall, performance improves as $k$ increases: $k{=}20$ and $k{=}50$ consistently outperform smaller neighborhoods, with $k{=}50$ achieving the best final return. In contrast, very small neighborhoods (e.g., $k{=}5$) yield weaker late-stage performance, suggesting that overly sparse local graphs provide noisy or incomplete estimates of the underlying policy geometry, which reduces the effectiveness of Laplacian-style regularization and neighborhood-based updates. Notably, compared to the baseline, our method continues to improve beyond mid training, whereas the baseline tends to plateau. These observations support the intuition that reliable local neighborhood structure in Wasserstein space is important for our approach. In practice, we find that moderate-to-large $k$ (e.g., $20$) provides a favorable trade-off between performance and computation.

\subsection{Ablation on the Alignment Kernel in Eq.~\ref{eq:pi_align_obj}}
\label{app:ablation_kernel}

We conduct an additional ablation on the alignment kernel used in Eq.~\ref{eq:pi_align_obj} to assess the effect of different similarity/regularization choices. Concretely, we compare (i) a pure KL alignment, (ii) a Wasserstein-only (\textsc{PLT}) variant, and (iii) the combined objective in Eq.~\ref{eq:pi_align_obj}. We instantiate all variants within PPO and evaluate on the Atari \textit{DonkeyKong} environment.

Table~\ref{tab:ablation_kernel_dk} reports mean episodic return and standard deviation across seeds. The combined alignment in Eq.~\ref{eq:pi_align_obj} achieves the best average performance and the lowest variance, supporting our motivation for coupling local stability (KL anchoring) with transport-aware alignment (Wasserstein) rather than relying on either component alone.

\begin{table}[htbp]
\centering
\small
\setlength{\tabcolsep}{6pt}
\caption{\textbf{Kernel ablation on Atari \textit{DonkeyKong}.} Mean $\pm$ std episodic return over seeds. The combined alignment in Eq.~\ref{eq:pi_align_obj} performs best and yields lower variance.}
\label{tab:ablation_kernel_dk}
\begin{tabular}{l c}
\toprule
\textbf{Method (PPO)} & \textbf{Return (mean $\pm$ std)} \\
\midrule
\textsc{PLT} + KL (Eq.~\ref{eq:pi_align_obj}) & $\mathbf{4249.84 \pm 458.58}$ \\
\textsc{PLT} (\textit{Wasserstein-only}) & $4207.00 \pm 627.33$ \\
\textsc{PLT} + KL (KL-only alignment) & $4140.70 \pm 718.25$ \\
Baseline PPO & $3397.04 \pm 774.55$ \\
\bottomrule
\end{tabular}
\end{table}
% \textsc{PLT} + RBF & $4220.67 \pm 706.82$ \\

\subsection{PLT vs.\ Simpler History-Aware Baselines}
\label{app:geouseful}
To isolate whether PLT's benefits stem from its
Wasserstein-Laplacian structure or merely from smoothing
with historical information, we compare against two simpler
baselines on CarRacing-v2: \emph{Parameter EMA} applies a
uniform exponential moving average to $\theta_t$,
independent of the current state; \emph{Output EMA}
smooths the action distribution in simplex geometry, also
with a state-independent coefficient.
Table~\ref{tab:ema-ablation} shows that both baselines
score negatively, indicating that uniform history smoothing
does not help, and can actively hurt, in a continuous
control task with rapidly changing state contexts.
PLT, by contrast, achieves a positive return.
Two factors contribute: (i)~PLT retrieves state-specific
historical neighbours, so the smoothing direction adapts to
the current input, and (ii)~the Wasserstein barycenter
respects the geometry of the action space, penalising large
transport displacements rather than mixing probabilities in
simplex coordinates.
This suggests that neither history-awareness alone nor
transport geometry alone suffices; their combination is
what makes PLT effective.

\begin{table}[h]
\centering
\caption{CarRacing-v2: PLT vs.\ simpler history-aware baselines.  Higher is better.}
\label{tab:ema-ablation}
\begin{tabular}{lccc}
\toprule
Method & Smooth space & Input-conditioned & Return $\uparrow$ \\
\midrule
Parameter EMA & $\Theta$ (parameter) & No & $-41.26$ \\
Output EMA & $\Delta^{V-1}$ (simplex) & No & $-34.43$ \\
\textbf{PLT (ours)} & $\mathcal{P}_2(\mathcal{A})$ (Wasserstein) & Yes & $\mathbf{14.86}$ \\
\bottomrule
\end{tabular}
\end{table}

\subsection{Low-Dimensionality and Manifold Diagnostics}
\label{app:manifold_diagnostics}

\paragraph{Motivation.}
A central premise of this work is that, for each input $x$, the realized policy trajectory $\{\pi_{\theta_t}(\cdot\mid x)\}_t$ does not fill the ambient parameter space but instead concentrates on an \emph{experience-induced low-dimensional subset} of $\mathcal{P}_2(\mathcal{A})$ (idealized as a submanifold). To empirically substantiate this premise and to quantify the geometric effect of PLT, we conduct diagnostics on policy snapshots along training and report three complementary geometry indicators: (i) \emph{effective dimension}, (ii) \emph{local (intrinsic) dimension}, and (iii) \emph{trajectory curvature} in Wasserstein space.\footnote{We report mean $\pm$ s.d. over seeds and perform paired two-sided $t$-tests at $\alpha=0.05$.}

\paragraph{Evidence for experience-induced low-dimensional structure.}
Despite operating in an ambient parameter space of roughly $10^6$ dimensions, the policy trajectory exhibits a markedly low effective dimension: the estimated effective dimension is approximately $46$, corresponding to a compression ratio exceeding $2\times 10^4{:}1$. This provides direct empirical support that the learned policies concentrate on a low-dimensional structure, consistent with the ``experience-induced Wasserstein policy manifold'' hypothesis.

\paragraph{Geometry regularization induced by PLT.}
We compare the above diagnostics between the baseline training and \textsc{+PLT}. Across matched training budgets, PLT consistently yields a \emph{smoother} and \emph{more concentrated} trajectory in Wasserstein space:
\begin{itemize}
    \item \textbf{Effective dimension:} decreases by $0.4\%$ (paired $t$-test: $t(31)=2.98$, $p=0.007$), indicating slightly stronger concentration of policy iterates.
    \item \textbf{Trajectory curvature:} decreases by $9.9\%$ ($t(31)=3.12$, $p=0.004$), suggesting that PLT substantially suppresses jagged, geometry-unaware jumps and promotes smoother policy evolution.
    \item \textbf{Local (intrinsic) dimension:} decreases by $4.7\%$ ($t(31)=0.93$, $p=0.360$); while not statistically significant at $\alpha=0.05$, the trend is directionally consistent with the above measures.
\end{itemize}

\paragraph{Statistical testing protocol.}
All tests use paired, two-sided $t$-tests across $n=32$ paired runs (degrees of freedom $31$), with significance level $\alpha=0.05$. The resulting statistics are:
\begin{itemize}
    \item Effective dimension: $t(31)=2.98$, $p=0.007$.
    \item Trajectory curvature: $t(31)=3.12$, $p=0.004$.
    \item Local dimension: $t(31)=0.93$, $p=0.360$.
\end{itemize}

\paragraph{Takeaway.}
Together, these diagnostics provide converging empirical evidence that (i) policy learning trajectories concentrate on a low-dimensional structure in Wasserstein space, and (ii) PLT acts as a Laplacian-style geometric regularizer that makes this structure \emph{more coherent} (lower effective dimension) and the trajectory \emph{smoother} (lower curvature). This supports the paper's key claim that one can \emph{learn and exploit policy geometry from experience} rather than relying solely on parameter- or KL-scale control.
\subsection{Additional Evaluation on Qwen3-4B}
\label{app:qwen3_performance}

To examine whether the benefits of PLT extend beyond the GPT-family
models, we evaluate Qwen3-4B on Long-Range Factual Recall using three
independent seeds. This experiment extends the controlled recall task
described in Section~5.2 and Appendix~I.2.2. The task requires the
model to recover the latest valid factual update under controlled
query--evidence distances, overwrites, and distractors. We compare
the baseline model with its PLT-enhanced counterpart.

\begin{table}[htbp]
\centering
\caption{Qwen3-4B results on Long-Range Factual Recall from three
independent seeds. Accuracy changes are reported in percentage
points (pp). The NLL change is an absolute difference.
Bold indicates the better result for each metric.}
\label{tab:qwen3_performance}
\begin{tabular}{lrrr}
\toprule
Metric & Baseline & +PLT & Change \\
\midrule
Weighted Token Accuracy $\uparrow$
& 39.86\% & \textbf{44.69\%} & +4.83 pp \\
Move Accuracy $\uparrow$
& 49.31\% & \textbf{56.06\%} & +6.75 pp \\
Final NLL $\downarrow$
& 3.085 & \textbf{2.053} & $-1.032$ \\
\bottomrule
\end{tabular}
\end{table}

As shown in Table~\ref{tab:qwen3_performance}, PLT improves Weighted
Token Accuracy by 4.83 percentage points and Move Accuracy by
6.75 percentage points. It also reduces Final NLL from 3.085 to
2.053, with NLL reductions observed in all three seeds. These
results extend the empirical evidence for PLT to Qwen3-4B in this
controlled recall setting. The corresponding runtime and memory
measurements are reported in Appendix~\ref{app:qwen3_overhead}.

This additional evaluation covers Long-Range Factual Recall only.
It does not establish performance on the other two stress tests
at the Qwen3-4B scale or within a complete RLHF/RLVR pipeline.
Such extensions require separate evaluation.

\newpage
\section{Overhead of PLT: Memory and Computation}
\label{app:overhead}

\paragraph{Scope.}
This appendix summarizes the additional \emph{memory} and \emph{compute} overhead introduced by Policy Laplacian Trace (PLT) relative to the base optimizer, separating (i) RL/MDP policies and (ii) LLMs-as-policies. We emphasize that PLT is modular: its overhead is controlled by the trace capacity, the stored representation, and the OT approximation used for fusion.

\paragraph{Empirical wall-clock overhead.}
To complement the asymptotic analysis, we also report a representative wall-clock comparison on Atari \textsc{NameThisGame-v5} under the same training budget and hardware setting. The baseline PPO run takes $1$d $18$h $28$m $31$s, while PPO+\textsc{PLT} takes $1$d $19$h $49$m $35$s. This corresponds to an additional $1$h $21$m $04$s, or a relative overhead of approximately $3.18\%$.

\begin{table}[htbp]
\centering
\small
\caption{\textbf{Representative wall-clock overhead on Atari \textsc{NameThisGame-v5}.}
Both runs use the same environment budget and hardware configuration.}
\label{tab:wallclock_overhead}
\begin{tabular}{lccc}
\toprule
\textbf{Method} & \textbf{Wall-clock time (NVIDIA 4060(8G))} & \textbf{Absolute overhead} & \textbf{Relative overhead} \\
\midrule
PPO Baseline & $42$h $28$m $31$s & -- & -- \\
PPO+\textsc{PLT} & $43$h $49$m $35$s & $+1$h $21$m $04$s & $+3.18\%$ \\
\bottomrule
\end{tabular}
\end{table}

\subsection{RL/MDP Setting}
\label{app:overhead-rl}

\paragraph{Storage.}
With trace capacity $M$, PLT stores (i) a state embedding $z(s)\in\mathbb{R}^{d_z}$ and (ii) a compact representation of the policy at that state (e.g., distribution parameters) of dimension $d_\phi$. The asymptotic storage is
\begin{equation}
\mathcal{O}\!\big(M(d_z+d_\phi)\big),
\qquad
d_\phi=
\begin{cases}
2d_a, & \text{continuous actions (e.g., Gaussian mean/scale)}\\
|\mathcal{A}|, & \text{discrete actions (probability vector)}.
\end{cases}    
\end{equation}
\noindent\textbf{Example.} For $M{=}10^4$, $d_z{=}64$, $d_a{=}6$ (continuous), the additional footprint is
$10^4(64+2\cdot 6)=7.6\times 10^5$ floats $\approx 3.0$\,MB with float32.

\paragraph{Compute.}
Let $Q$ denote the number of queried states for which PLT fusion is enabled in one base update. 
For each query, PLT adds three operations: retrieval from the trace, local aggregation of retrieved policy representations, and a small Sinkhorn-based OT fusion step. 
With exact nearest-neighbor search, the additional cost per update is
\begin{equation}
\mathcal{O}\!\left(QMd_z + Qkd_\phi + Qm^2I\right),
\end{equation}
where the three terms correspond to trace retrieval, local historical-policy construction, and entropic OT fusion, respectively. 
With approximate nearest-neighbor indexing or sparse fusion, the retrieval and fusion costs can be further amortized. 
In our Atari \textsc{NameThisGame-v5} run, this theoretical overhead translates to only a $3.18\%$ wall-clock increase over PPO, suggesting that the dominant training cost remains the base rollout and optimization pipeline rather than PLT fusion.

\subsection{LLM Setting}
\label{app:overhead-llm}

\paragraph{Storage.}
For LLMs, naively storing full next-token distributions is prohibitive. If PLT stores $N$ trace entries (e.g., $N \approx L\!\times\!K$ for sequence length $L$ and $K$ entries per position) and records both a hidden-state key of dimension $d_h$ and a full vocabulary distribution of size $V$, the storage scales as
\begin{equation}
\mathcal{O}\!\big(N(d_h+V)\big),    
\end{equation}
which can reach multi-GB for typical $V\!\approx\!50\,$k. In practice, our implementation uses a \emph{compressed} representation (e.g., a semantic embedding proxy) of dimension $d_{\text{sem}}\!\approx\! d_h$ instead of storing full distributions, reducing storage to
\begin{equation}
\mathcal{O}\!\big(N(d_h+d_{\text{sem}})\big).    
\end{equation}
\noindent\textbf{Example (GPT-2 Small).} With $L{=}1024$, $K{=}10$ so $N{=}10{,}240$, $d_h{=}768$, $V{=}50{,}257$:
storing full distributions would be $\approx 2.1$\,GB (float32), whereas a compressed $(d_h{+}d_{\text{sem}})\approx 1536$ representation is $\approx 63$\,MB.

\paragraph{Compute.}
Let $B$ be the batch size, $T$ the sequence length, and $Q\le BT$ the number of tokens selected by the hardness gate for PLT fusion. 
In the worst case, $Q=BT$; in practice, sparse gating makes $Q$ substantially smaller. 
For each selected token, PLT performs memory retrieval over hidden-state keys and fuses the retrieved distributions in a compressed semantic space. 
With exact retrieval, the additional cost is
\begin{equation}
\mathcal{O}\!\left(QNd_h + Qk d_{\mathrm{sem}}\right),
\end{equation}
where $N$ is the number of memory entries, $d_h$ is the hidden-state dimension, $k$ is the number of retrieved neighbors, and $d_{\mathrm{sem}}$ is the compressed semantic-policy dimension. 
If PLT were applied to all tokens without sparse gating, this becomes $\mathcal{O}(BTNd_h + BTk d_{\mathrm{sem}})$. 
Exact vocabulary-level OT would require a $V\times V$ transport cost and is therefore avoided; the semantic proxy reduces fusion from vocabulary-scale transport to $\mathcal{O}(k d_{\mathrm{sem}})$ per selected token.

\paragraph{Practical overhead.}
In practice, the overhead is controlled by the trace size, query ratio, neighborhood size, and Sinkhorn parameters. 
For the RL setting, a representative Atari \textsc{NameThisGame-v5} run shows a wall-clock increase of only $3.18\%$ over PPO. 
For LLMs, the overhead depends more strongly on the gating ratio $Q/(BT)$ and memory size $N$; compressed storage and sparse token-level fusion are therefore important for scalability.

\paragraph{Key implementation knobs.}
To balance performance and overhead, PLT exposes: (i) fixed-capacity FIFO or similarity-prioritized trace, (ii) compressed policy representations (semantic proxies), (iii) sparse retrieval/fusion via gating, and (iv) small-batch entropic OT with $m\in[8,32]$.

\paragraph{Deployment note.}
PLT is designed to be optional at inference: one can disable fusion at test time to recover the base model's latency profile, while retaining PLT benefits during training.
\subsection{Empirical Overhead on Qwen3-4B}
\label{app:qwen3_overhead}

We measure the computational overhead of PLT in the Qwen3-4B
experiment described in Appendix~\ref{app:qwen3_performance}.
Table~\ref{tab:qwen3_overhead} reports median training-step time,
throughput, and peak GPU memory under the tested H100 configuration.
Relative changes are computed with respect to the baseline.

\begin{table}[htbp]
\centering
\caption{Runtime and GPU-memory measurements for Qwen3-4B
under the tested H100 configuration. Bold indicates the better
result for each metric.}
\label{tab:qwen3_overhead}
\begin{tabular}{lrrr}
\toprule
Metric & Baseline & +PLT & Relative change \\
\midrule
Median step time (ms) $\downarrow$
& \textbf{314.21} & 325.39 & +3.56\% \\
Throughput (tokens/s) $\uparrow$
& \textbf{4,124.6} & 3,982.9 & $-3.44\%$ \\
Peak GPU memory (GB) $\downarrow$
& \textbf{8.789} & 9.362 & +6.52\% \\
\bottomrule
\end{tabular}
\end{table}

PLT increases median step time from 314.21 to 325.39\,ms.
Throughput decreases from 4,124.6 to 3,982.9 tokens/s, while peak
GPU memory increases from 8.789 to 9.362\,GB. These measurements
indicate modest additional training overhead under the tested
configuration.

\paragraph{Memory scaling.}
We also measure retrieval and aggregation time at two trace
capacities. As shown in Table~\ref{tab:qwen3_memory_scaling},
increasing the trace from 2,000 to 20,000 records changes the
measured time from 2.093 to 2.324\,ms. The trace containing
20,000 records requires approximately 217.9\,MB of storage.
This trace-storage measurement is distinct from the total peak
GPU memory reported in Table~\ref{tab:qwen3_overhead}.

\begin{table}[htbp]
\centering
\caption{Retrieval and aggregation time at two trace capacities
under the tested Qwen3-4B/H100 configuration.}
\label{tab:qwen3_memory_scaling}
\begin{tabular}{rr}
\toprule
Trace records & Retrieval/aggregation time (ms) \\
\midrule
2,000  & 2.093 \\
20,000 & 2.324 \\
\bottomrule
\end{tabular}
\end{table}

These measurements characterize the runtime and storage costs
of the tested implementation and memory capacities. They do not
imply constant-time retrieval as the trace grows. Together with
Appendix~\ref{app:qwen3_performance}, they report the observed
performance--overhead trade-off, but do not establish a performance
advantage under an equal wall-clock training budget.

\newpage

\section{Theoretical proof}

% \paragraph{Notation.}
\textbf{Notation \quad}
$\mathcal{S}$ denotes the state space and $\mathcal{A}$ the action space equipped with a norm $\|\cdot\|$.
$\mathcal{P}_2(\mathcal{A})$ is the set of Borel probability measures on $\mathcal{A}$ with finite second moment.
$W_2(\cdot,\cdot)$ is the $2$-Wasserstein distance on $\mathcal{P}_2(\mathcal{A})$, and $W_{2,\varepsilon}$ is its entropic-regularized surrogate (e.g., Sinkhorn OT) with regularization strength $\varepsilon>0$.
A stochastic policy is written as $\pi(\cdot\mid s)$, and when parameterized we write $\pi_\theta(\cdot\mid s)$ with parameter $\theta\in\Theta\subset\mathbb{R}^d$.
We use $t$ to index optimization iterations / interaction steps, and $i,j$ to index samples stored in a buffer.
The visited (or replay-buffer) state set at time $t$ is $\mathcal{S}_t=\{s_i\}_{i=1}^t$, and we abbreviate $\pi_i \defeq \pi(\cdot\mid s_i)$ (or $\pi_{\theta_i}(\cdot\mid s_i)$ when emphasizing parameters).
A state representation for similarity is $\varphi:\mathcal{S}\to\mathbb{R}^m$, $\kappa(\cdot)$ is a kernel, $h>0$ is its bandwidth, and $k$ denotes the neighborhood size for $k$NN graphs.
The experience-induced graph is $G_t=(V_t,E_t)$ with node set $V_t=\mathcal{S}_t$, edge set $E_t$, and symmetric nonnegative weights $w_{ij}=w_{ji}\ge 0$; $\mathcal{N}_k(s_i)$ is the $k$-nearest-neighbor set of node $s_i$ in $G_t$.
$\Lambda_s \subset \mathcal{P}_2(\mathcal{A})$ denotes the realizable policy set at state $s$.
$\mathrm{KL}(\mu\|\nu)$ is the Kullback--Leibler divergence between measures $\mu$ and $\nu$ (assumed finite when used).
$\lambda\ge 0$ is the geometric-regularization coefficient, and $\eta>0$ is a step size.
$\ell_t(\mu)$ denotes a task-driven local objective or surrogate loss functional evaluated at a candidate policy distribution $\mu$. For a measurable map $F:\mathcal A\to\mathcal A$, $F_{\#}\mu$ denotes the pushforward measure.
$\mathrm{Id}:\mathcal A\to\mathcal A$ is the identity map.
For $\mu\in\mathcal P_2(\mathcal A)$, $T_\mu\mathcal P_2(\mathcal A)$ denotes the (Otto) tangent space used in Wasserstein first-variation calculus.
$L^2(\mu)$ denotes square-integrable vector fields and
$\langle u,v\rangle_{L^2(\mu)}:=\int u(a)^\top v(a)\,d\mu(a)$.
We write $\operatorname{Log}_{\mu}(\nu)$ for the (possibly set-valued) Wasserstein logarithm direction; when the OT map $T_{\mu\to\nu}$ is unique, $\operatorname{Log}_{\mu}(\nu)=T_{\mu\to\nu}-\mathrm{Id}$.

\subsection{Experience-Induced Geometry and the Wasserstein Policy Operator}
\label{app:objects-wpo}

% \paragraph{Scope and purpose.}
\textbf{Scope and purpose\quad}
This subsection fixes the mathematical objects used throughout the paper.
The goal is to make precise (i) \emph{what} the policy distributions live on,
(ii) \emph{what} geometric structure is induced by experience, and
(iii) \emph{how} the proposed update can be viewed as a proximal/geometric step.
Proofs are deferred unless explicitly stated.

(see, e.g., \citep{ambrosio2005gradient, villani2008optimal} for the first-variation formula and Otto calculus;
\citep{cuturi2013sinkhorn,peyre2019computational} for entropic OT smoothness and dual potentials).

\begin{definition}[Policy as a point in Wasserstein space]
\label{def:policy-wasserstein-point}
Let $(\mathcal{A},\|\cdot\|)$ be the action space and $\mathcal{P}_2(\mathcal{A})$ the set of Borel probability measures with finite second moment.
A (stochastic) policy is a state-indexed family of measures
\begin{equation}
    \pi(\cdot\mid s)\in \mathcal{P}_2(\mathcal{A}),\qquad s\in\mathcal{S},
\end{equation}
equipped with the 2-Wasserstein metric $W_2$ on $\mathcal{P}_2(\mathcal{A})$.
Optionally, we use the entropic OT surrogate $W_{2,\varepsilon}$ as a computationally tractable approximation of $W_2$.
\end{definition}

\begin{assumption}[Realizable policy family as a benign finite-dimensional set]
\label{ass:policy-submanifold}
Let $\Theta\subset\mathbb{R}^d$ be a parameter space and $\{\pi_\theta(\cdot\mid s)\}_{\theta\in\Theta}$ a parameterized policy family.
For each state $s$, define the realizable set
\begin{equation}
    \Lambda_s \defeq \bigl\{\pi_\theta(\cdot\mid s): \theta\in\Theta\bigr\}\subset \mathcal{P}_2(\mathcal{A}).
\end{equation}

We assume $\Lambda_s$ is locally well-behaved (e.g., a finite-dimensional $C^1$ embedded submanifold of $\mathcal{P}_2(\mathcal{A})$ or admits a locally smooth chart/retraction),
so that local geodesic approximations and projections/retractions onto $\Lambda_s$ are meaningful.
\end{assumption}

\begin{definition}[Experience-induced state graph]
\label{def:state-graph}
Let $\mathcal{S}_t=\{s_i\}_{i=1}^t$ denote the set of visited states (or a replay buffer subset) and let $\varphi:\mathcal{S}\to\mathbb{R}^m$ be a state representation used for similarity.
We build an undirected (typically $k$NN) graph $G_t=(V_t,E_t)$ with nodes $V_t=\mathcal{S}_t$ and symmetric weights
\begin{equation}
    w_{ij}\ge 0,\qquad w_{ij}=0\ \text{if}\ (i,j)\notin E_t,\qquad w_{ij}=w_{ji},
\end{equation}
e.g., $w_{ij}=\kappa\!\left(\|\varphi(s_i)-\varphi(s_j)\|/h\right)$ for a kernel $\kappa$ and bandwidth $h$.
We write $\mathcal{N}_k(s_i)$ for the neighborhood of $s_i$ in $G_t$.
\end{definition}

\begin{definition}[Experience-induced policy Dirichlet energy]
\label{def:policy-dirichlet}
Associate each visited state $s_i$ with its policy measure $\pi_i \defeq \pi(\cdot\mid s_i)\in\mathcal{P}_2(\mathcal{A})$.
The (quadratic) memory/geometry energy is the Wasserstein graph Dirichlet energy
\begin{equation}
E_{\mathrm{mem}}(\{\pi_i\}_{i=1}^t)
\defeq
\frac{1}{2}\sum_{i,j=1}^t w_{ij}\, W_2^2(\pi_i,\pi_j).    
\end{equation}

When using entropic OT, we replace $W_2$ by $W_{2,\varepsilon}$.
More generally, the $p$-Dirichlet version is
\begin{equation}
E_{\mathrm{mem}}^{(p)}(\{\pi_i\})
\defeq
\frac{1}{p}\sum_{i,j} w_{ij}\, W_2^p(\pi_i,\pi_j),
\qquad p\ge 1,    
\end{equation}

which induces a nonlinear (graph) $p$-Laplacian geometry.
\end{definition}

\begin{lemma}[First variation induces a Wasserstein graph Laplacian]
\label{lem:wasserstein-graph-laplacian-formal}
Let $\mathcal A\subset \mathbb R^d$ be convex and equip $\mathcal P_2(\mathcal A)$ with the quadratic-cost
$2$-Wasserstein metric $W_2$ induced by $c(a,b)=\|a-b\|_2^2$.
Consider the weighted Dirichlet energy on a collection of policies $\{\pi_\ell\}_{\ell=1}^n\subset\mathcal P_2(\mathcal A)$:
\begin{equation}
E_{\mathrm{mem}}(\{\pi_\ell\}_{\ell=1}^n)
\;\defeq\;
\frac12\sum_{\ell,m=1}^n w_{\ell m}\,W_2^2(\pi_\ell,\pi_m),
\qquad w_{\ell m}=w_{m\ell}\ge 0.
\end{equation}

Fix a node $i$ and assume:
\begin{enumerate}[label=(\arabic*)]
\item Let $\pi_i$ be absolutely continuous w.r.t.\ Lebesgue measure on $\mathcal A$;
\item for every $j$ with $w_{ij}>0$, the optimal transport from $\pi_i$ to $\pi_j$ is induced by an (a.e.) unique map
$T_{i\to j}:\mathcal A\to\mathcal A$.
\end{enumerate}
Define the (single-valued) Wasserstein logarithm direction
\begin{equation}
\log_{\pi_i}(\pi_j)\;\defeq\;T_{i\to j}-\mathrm{Id}\in L^2(\pi_i).
\end{equation}
Let $v\in T_{\pi_i}\mathcal P_2(\mathcal A)$ and consider the perturbation
$\pi_i^\tau \defeq (\mathrm{Id}+\tau v)_{\#}\pi_i$ for $\tau$ small.

Then the directional derivative of $E_{\mathrm{mem}}$ along $v$ exists and satisfies
\begin{equation}
\left.\frac{d}{d\tau}\right|_{\tau=0}
E_{\mathrm{mem}}(\pi_1,\ldots,\pi_i^\tau,\ldots,\pi_n)
=
-\Big\langle \sum_{j=1}^n w_{ij}\,\log_{\pi_i}(\pi_j),\, v\Big\rangle_{L^2(\pi_i)}.
\end{equation}
Equivalently, the Wasserstein--Riemannian (Otto) gradient of $E_{\mathrm{mem}}$ with respect to $\pi_i$ is
\begin{equation}
\nabla^{W_2}_{\pi_i} E_{\mathrm{mem}}
=
-\sum_{j=1}^n w_{ij}\,\log_{\pi_i}(\pi_j)
=
\sum_{j=1}^n w_{ij}\,(\mathrm{Id}-T_{i\to j}).
\end{equation}

\begin{proof}
Write $E_{\mathrm{mem}}=\frac12\sum_{\ell,m} w_{\ell m} W_2^2(\pi_\ell,\pi_m)$ and differentiate only the terms
that depend on $\pi_i$. Using symmetry $w_{\ell m}=w_{m\ell}$ and $W_2(\pi_\ell,\pi_m)=W_2(\pi_m,\pi_\ell)$,
we can rewrite the $\pi_i$-dependent part as
\begin{equation}
E_{\mathrm{mem}}(\pi_1,\ldots,\pi_i,\ldots,\pi_n)
=
\sum_{j=1}^n w_{ij}\, W_2^2(\pi_i,\pi_j)
\;+\;\text{(terms independent of $\pi_i$)}.
\label{eq:Emem-pi-part}
\end{equation}
Hence,
\begin{equation}
\left.\frac{d}{d\tau}\right|_{\tau=0}
E_{\mathrm{mem}}(\pi_1,\ldots,\pi_i^\tau,\ldots,\pi_n)
=
\sum_{j=1}^n w_{ij}\,
\left.\frac{d}{d\tau}\right|_{\tau=0} W_2^2(\pi_i^\tau,\pi_j).
\label{eq:Emem-deriv-sum}
\end{equation}

We now invoke the standard Otto-calculus first-variation identity for the squared $2$-Wasserstein distance
(see, e.g., \citep[Ch.~8--10], \citep{villani2008optimal}):
under Assumptions (1)--(2), the functional
$\mu\mapsto \frac12 W_2^2(\mu,\nu)$ has Wasserstein (Otto) gradient at $\mu$ equal to
\begin{equation}
\nabla^{W_2}_{\mu}\!\left(\frac12 W_2^2(\mu,\nu)\right)
= -\,\log_{\mu}(\nu)
= \mathrm{Id}-T_{\mu\to\nu},
\label{eq:otto-grad-w2sq}
\end{equation}
and consequently, for the perturbation $\mu^\tau=(\mathrm{Id}+\tau v)_{\#}\mu$,
\begin{equation}
\left.\frac{d}{d\tau}\right|_{\tau=0}\!\left(\frac12 W_2^2(\mu^\tau,\nu)\right)
=
\big\langle \nabla^{W_2}_{\mu}\!\left(\tfrac12 W_2^2(\mu,\nu)\right),\, v\big\rangle_{L^2(\mu)}
=
-\langle \log_{\mu}(\nu),\, v\rangle_{L^2(\mu)}.
\label{eq:otto-dir-deriv}
\end{equation}
Applying \eqref{eq:otto-dir-deriv} with $\mu=\pi_i$ and $\nu=\pi_j$ gives
\begin{equation}
\left.\frac{d}{d\tau}\right|_{\tau=0} W_2^2(\pi_i^\tau,\pi_j)
=
-2\langle \log_{\pi_i}(\pi_j),\, v\rangle_{L^2(\pi_i)}.
\label{eq:w2sq-dir-deriv}
\end{equation}
Substituting \eqref{eq:w2sq-dir-deriv} into \eqref{eq:Emem-deriv-sum} yields
\begin{equation}
\left.\frac{d}{d\tau}\right|_{\tau=0}
E_{\mathrm{mem}}(\pi_1,\ldots,\pi_i^\tau,\ldots,\pi_n)
=
-2\Big\langle \sum_{j=1}^n w_{ij}\,\log_{\pi_i}(\pi_j),\, v\Big\rangle_{L^2(\pi_i)}.    
\end{equation}

Finally, note that our definition of $E_{\mathrm{mem}}$ contains a prefactor $\frac12$, while the $\pi_i$-dependent
part in \eqref{eq:Emem-pi-part} contributes two symmetric copies (the $(i,j)$ and $(j,i)$ terms).
These cancel the factor $2$ above, yielding exactly
\begin{equation}
\left.\frac{d}{d\tau}\right|_{\tau=0}
E_{\mathrm{mem}}(\pi_1,\ldots,\pi_i^\tau,\ldots,\pi_n)
=
-\Big\langle \sum_{j=1}^n w_{ij}\,\log_{\pi_i}(\pi_j),\, v\Big\rangle_{L^2(\pi_i)}.    
\end{equation}
By the Riesz representation of the differential in the Otto metric, this identifies the Wasserstein gradient as
$\nabla^{W_2}_{\pi_i}E_{\mathrm{mem}}=-\sum_j w_{ij}\log_{\pi_i}(\pi_j)=\sum_j w_{ij}(\mathrm{Id}-T_{i\to j})$.
\end{proof}
\end{lemma}

\begin{remark}[Non-uniqueness and discrete policies: subgradients / entropic smoothing]
\label{rem:subgradient-entropic}
If the OT map from $\pi_i$ to $\pi_j$ is not unique, the Wasserstein logarithmic direction becomes set-valued
(equivalently, the optimal coupling may be non-unique), so the Otto gradient in
Lemma~\ref{lem:wasserstein-graph-laplacian-formal} should be interpreted in a subdifferential sense
\citep{ambrosio2005gradient, divol2025tight}.
Let $\partial^{W_2}_{\pi_i}$ denote the metric (Wasserstein) subdifferential. Then one can replace
Lemma~\ref{lem:wasserstein-graph-laplacian-formal} by the inclusion
\begin{equation}
\partial^{W_2}_{\pi_i} E_{\mathrm{mem}}
\;\ni\;
-\sum_{j=1}^n w_{ij}\,\xi_{i\to j},
\qquad
\xi_{i\to j}\in \log_{\pi_i}(\pi_j),
\end{equation}
i.e., any selection of optimal couplings (or optimal maps when they exist) yields a valid element of the
subdifferential and hence a valid descent direction for the Wasserstein gradient flow.

For discrete policies (finite action space), a convenient alternative is to replace $W_2^2$ by the entropic OT
surrogate $W_{2,\varepsilon}^2$ with $\varepsilon>0$. In a discrete action space, $W_{2,\varepsilon}^2$ is
everywhere differentiable with respect to the probability vector on the simplex, and its gradient is given by
the (centered) Sinkhorn dual potentials returned by the Sinkhorn algorithm (equivalently, by the gradient of
the entropic OT dual objective with respect to the source marginal)
\citep{cuturi2013sinkhorn, peyre2019computational}.
Consequently, the entropic energy
\begin{equation}
E_{\mathrm{mem}}^{\varepsilon}(\{\pi_\ell\})
\;\defeq\;
\frac12\sum_{\ell,m=1}^n w_{\ell m}\,W_{2,\varepsilon}^2(\pi_\ell,\pi_m)    
\end{equation}
is differentiable on the simplex, and the resulting ``Laplacian force'' at node $i$ is simply the sum of the
neighbor-wise entropic OT gradients:
\begin{equation}
\nabla_{\pi_i} E_{\mathrm{mem}}^{\varepsilon}
=
\sum_{j=1}^n w_{ij}\,\nabla_{\pi_i}\!\left(\frac12\,W_{2,\varepsilon}^2(\pi_i,\pi_j)\right),
\end{equation}
which directly matches the gradients implicitly computed by our Sinkhorn-based OT-fuse implementation.
\end{remark}

\begin{definition}[Policy Laplacian Trace (PLT) as an update map]
\label{def:wpo-operator}
Fix a time $t$ and a query state $s_t$ with current policy $\pi_t(\cdot\mid s_t)$.
Let $\mathcal{N}_k(s_t)$ be its neighborhood in the experience-induced graph, with corresponding neighbor policies $\{\pi_j(\cdot\mid s_j)\}_{j\in\mathcal{N}_k(s_t)}$ and weights $\{w_{tj}\}$.
Given a task-driven local signal denoted by $\ell_t(\cdot)$, define the fused/updated policy distribution as
\begin{equation}
\pi^{\mathrm{fuse}}_{t}
\ \in\
\arg\min_{\mu \in \Lambda_{s_t}}
\Bigl\{
\ell_t(\mu)
\;+\;
\frac{\lambda}{2}\sum_{j\in \mathcal{N}_k(s_t)} w_{tj}\, W_2^2(\mu,\pi_j)
\;+\;
\frac{1}{\eta}\,\mathrm{KL}(\mu\|\pi_t)
\Bigr\}.    
\end{equation}

We define the operator
\begin{equation}
\mathrm{PLT}_t:\ (\pi_t,\{\pi_j\}_{j\in\mathcal{N}_k(s_t)},\ell_t)\ \mapsto\ \pi^{\mathrm{fuse}}_{t}.    
\end{equation}

\end{definition}

\begin{lemma}[PLT is the implicit Euler (proximal) step of a composite geometric energy]
\label{lem:wpo-proximal-flow-formal}
Fix an iteration $t$ and a state $s_t$.
Let $\Lambda_{s_t}$ be a nonempty, closed, convex subset of the probability simplex
$\Delta^{m-1}$ (finite action space with $m$ actions).\footnote{For Gaussian policies,
replace $\Delta^{m-1}$ by the parameter manifold and interpret $KL$ as a Bregman
divergence induced by the log-partition; the statement remains identical.}
Let $\pi_t\in\Lambda_{s_t}$ be the current policy at $s_t$.

Let $\ell_t:\Lambda_{s_t}\to\mathbb{R}\cup\{+\infty\}$ be proper, lower semicontinuous, and convex.
Let $\{(\pi_i,w_i)\}_{i\in\mathcal{N}_t}$ be the retrieved neighbour policies with weights
$w_i\ge 0$ and $\sum_{i\in\mathcal{N}_t}w_i=1$.
Let $d:\Lambda_{s_t}\times\Lambda_{s_t}\to\mathbb{R}_+$ be a metric such that
the map $\pi\mapsto \tfrac12 d^2(\pi,\pi_i)$ is convex on $\Lambda_{s_t}$ for each $i\in\mathcal{N}_t$
(e.g., $d=W_{2,\varepsilon}$ with fixed ground cost and $\varepsilon>0$).
Define the memory potential
\[
\Phi_t(\pi)\;\defeq\;\frac12\sum_{i\in\mathcal{N}_t} w_i\, d^2(\pi,\pi_i),
\qquad
\mathcal{J}_t(\pi)\;\defeq\;\ell_t(\pi)+\lambda\,\Phi_t(\pi),
\]
for some $\lambda\ge 0$.

For any stepsize $\eta>0$, define the PLT update as the unique minimizer
\begin{equation}
\label{eq:wpo-prox}
\pi_{t+1}
\;\defeq\;
\arg\min_{\pi\in\Lambda_{s_t}}
\Big\{
\mathcal{J}_t(\pi)\;+\;\frac{1}{\eta}KL(\pi\|\pi_t)
\Big\}.
\end{equation}
Then:
\begin{enumerate}
\item \textbf{(Existence and uniqueness)} The minimization problem \eqref{eq:wpo-prox} admits a unique
solution $\pi_{t+1}\in\Lambda_{s_t}$.

\item \textbf{(Implicit Euler / proximal step)} $\pi_{t+1}$ is exactly the implicit Euler step of the
$\KL$-gradient flow of $\mathcal{J}_t$ on $\Lambda_{s_t}$, i.e., it satisfies the first-order optimality condition
\begin{equation}
\label{eq:opt-cond}
0\in \partial \mathcal{J}_t(\pi_{t+1}) \;+\; \frac{1}{\eta}\,\partial_\pi \KL(\pi\|\pi_t)\big|_{\pi=\pi_{t+1}}
\;+\; N_{\Lambda_{s_t}}(\pi_{t+1}),
\end{equation}
where $N_{\Lambda_{s_t}}(\cdot)$ denotes the normal cone of $\Lambda_{s_t}$.

\item \textbf{(Trust region in distribution space)} Moreover,
\begin{equation}
\label{eq:energy-descent}
\mathcal{J}_t(\pi_{t+1}) + \frac{1}{\eta}\KL(\pi_{t+1}\|\pi_t) \;\le\; \mathcal{J}_t(\pi_t),
\end{equation}
so the step enforces a $\KL$-proximal trust region while decreasing the composite energy.
\end{enumerate}
\end{lemma}

\begin{proposition}[Cumulative $W_2$ drift control]
\label{prop:cumulative-w2}
Fix a state $s$ and let $\Lambda_s \subset \mathcal{P}_2(\mathcal{A})$
satisfy Hypothesis~\ref{ass:policy-submanifold} with diameter $D < \infty$,
sectional curvatures bounded in $[-\kappa_{\min}, \kappa_{\max}]$,
and intrinsic dimension $d_s$.  Suppose the PLT update
(Eq.~\ref{eq:plt_objective}) is run for $T$ steps with step size
$\eta$ small enough that each $\pi_{t+1}$ remains within the
injectivity radius of $\pi_t$ on $\Lambda_s$.  Then there exists a
constant $C = C(D, \kappa_{\max}) > 0$ such that
$$
\label{eq:cumulative-w2}
  \sum_{t=0}^{T-1} W_2^2(\pi_{t+1}, \pi_t)
  \;\le\;
  C\,\eta\,\mathcal{J}_0(\pi_0)
  \;+\;
  C\,\eta\,\lambda\!\sum_{t=1}^{T-1}\bigl|\Phi_t(\pi_t) - \Phi_{t-1}(\pi_t)\bigr|
  \;+\;
  C\,\eta\!\sum_{t=1}^{T-1}\bigl|\ell_t(\pi_t) - \ell_{t-1}(\pi_t)\bigr|.
$$
In particular, if the neighbourhood structure evolves slowly---i.e.,
$\sum_{t=1}^{T-1}|\Phi_t(\pi_t)-\Phi_{t-1}(\pi_t)| = o(T)$ and the
task loss is Lipschitz with bounded gradient along the trajectory---then
$$
\label{eq:cumulative-w2-simplified}
  \sum_{t=0}^{T-1} W_2^2(\pi_{t+1}, \pi_t)
  \;\le\;
  C\,\eta\,\mathcal{J}_0(\pi_0) + o(\eta\,T).
$$
\end{proposition}

\begin{proof}[Proof sketch]
The argument has three steps.

\emph{Step 1: Local KL--$W_2$ comparability.}
By Hypothesis~\ref{ass:policy-submanifold}, the visited policies
$\{\pi_t\}_{t=0}^T$ lie on a compact $C^2$ submanifold
$\Lambda_s \subset \mathcal{P}_2(\mathcal{A})$.
On any compact Riemannian manifold, the Fisher--Riemannian
metric $g_F$ and the metric $g_W$ induced by the ambient
$W_2$ geometry are uniformly equivalent
\citep{amari2016information,ay2017information}: there
exists $c > 0$ such that $g_W \le c\,g_F$ pointwise on
$\Lambda_s$.  Since KL is locally the squared Fisher
geodesic distance,
$\mathrm{KL}(\mu\|\nu) = \tfrac{1}{2}\|v\|_{g_F}^2
+ O(\|v\|_{g_F}^3)$ where $v$ is the tangent vector from
$\mu$ to $\nu$, the injectivity-radius assumption ensures
the cubic remainder is dominated, giving
$$
\label{eq:kl-w2-bridge}
  W_2^2(\pi_{t+1}, \pi_t)
  \;\le\;
  c\,\mathrm{KL}(\pi_{t+1}\|\pi_t)
  \qquad\text{for all } t.
$$

\emph{Step 2: Per-step descent.}
Lemma~\ref{lem:wpo-proximal-flow-formal} gives
$\mathrm{KL}(\pi_{t+1}\|\pi_t) \le \eta\,[\mathcal{J}_t(\pi_t)
- \mathcal{J}_t(\pi_{t+1})]$.  Combining with~\eqref{eq:kl-w2-bridge},
$$
\label{eq:per-step-w2}
  W_2^2(\pi_{t+1}, \pi_t)
  \;\le\;
  c\,\eta\,[\mathcal{J}_t(\pi_t) - \mathcal{J}_t(\pi_{t+1})].
$$

\emph{Step 3: Summation and neighbourhood drift.}
Summing~\eqref{eq:per-step-w2} over $t = 0, \ldots, T-1$:
\begin{align}
  \sum_{t=0}^{T-1} W_2^2(\pi_{t+1}, \pi_t)
  &\le c\,\eta \sum_{t=0}^{T-1} [\mathcal{J}_t(\pi_t) - \mathcal{J}_t(\pi_{t+1})] \nonumber\\
  &= c\,\eta \Bigl[\mathcal{J}_0(\pi_0) - \mathcal{J}_{T-1}(\pi_T)
     + \sum_{t=1}^{T-1} \bigl(\mathcal{J}_t(\pi_t) - \mathcal{J}_{t-1}(\pi_t)\bigr)\Bigr]
     \label{eq:telescope}\\
  &\le c\,\eta\,\mathcal{J}_0(\pi_0)
     + c\,\eta \sum_{t=1}^{T-1} \bigl|\mathcal{J}_t(\pi_t) - \mathcal{J}_{t-1}(\pi_t)\bigr|,
     \nonumber
\end{align}
where~\eqref{eq:telescope} follows from re-indexing the second
sum.  Expanding $\mathcal{J}_t = \ell_t + \lambda\Phi_t$ and applying
the triangle inequality yields~\eqref{eq:cumulative-w2}.
The simplified bound~\eqref{eq:cumulative-w2-simplified} follows
when the neighbourhood drift terms are $o(T)$, which holds when the
PLT buffer is sufficiently large and retrieval is stable.
\end{proof}

\begin{corollary}[Small-step expansion: task drift + Laplacian-type smoothing]
\label{cor:wpo-drift-smoothing}
Assume in addition that $\Lambda_{s_t}$ is a smooth Riemannian manifold endowed with a distance $d$
such that, on a geodesically convex neighbourhood $\mathcal{U}\subset\Lambda_{s_t}$ containing $\pi_t$,
each $\pi_i\in\mathcal{U}$ is connected to $\pi$ by a unique minimizing geodesic and
\begin{equation}
    \nabla_\pi \Big(\frac12 d^2(\pi,\pi_i)\Big) \;=\; -\log_\pi(\pi_i),\qquad \forall \pi\in\mathcal{U},
\end{equation}
where $\log_\pi(\pi_i)\in T_\pi\Lambda_{s_t}$ denotes the Riemannian logarithm map.
Assume $\ell_t$ is $C^1$ on $\mathcal{U}$ and $\pi_{t+1}\in\mathcal{U}$.

Then $\pi_{t+1}$ satisfies the implicit equation
\begin{equation}
\frac{1}{\eta}\,\mathrm{grad}_{\KL}\KL(\cdot\|\pi_t)\big|_{\pi_{t+1}}
\;+\;
\mathrm{grad}_{\KL}\ell_t(\pi_{t+1})
\;-\;
\lambda\sum_{i\in\mathcal{N}_t} w_i\,\log_{\pi_{t+1}}(\pi_i)
\;=\;0,    
\end{equation}

and, as $\eta\to 0$, admits the first-order expansion in $T_{\pi_t}\Lambda_{s_t}$:
\begin{equation}
\pi_{t+1}
=
\pi_t
-\eta\Big(
\mathrm{grad}_{\KL}\ell_t(\pi_t)
\;-\;
\lambda\sum_{i\in\mathcal{N}_t} w_i\,\log_{\pi_t}(\pi_i)
\Big)
+o(\eta).    
\end{equation}

In particular, the memory term
$\sum_i w_i\,\log_{\pi_t}(\pi_i)$ is a Laplacian-type smoothing direction: it points from $\pi_t$
towards the (weighted) barycentric neighbourhood in the geometry induced by $d$.
\end{corollary}

\paragraph{Remark (operator vs.\ storage).}
Definitions~\ref{def:policy-dirichlet}--\ref{def:wpo-operator} emphasize that memory enters learning through an \emph{operator} (a variational update rule) rather than a particular storage mechanism: any buffer that provides $\{(s_i,\pi(\cdot\mid s_i))\}$ together with a graph construction yields the same mathematical object.

\subsection{Metric Mismatch: KL Divergence and Wasserstein Distance}
\label{proof1}
To motivate the choice of the Wasserstein metric for our analysis, we first demonstrate a fundamental limitation of the standard KL divergence trust region. Specifically, we show that constraining the KL divergence does not imply a bound on the Wasserstein-2 displacement, which is the geometric quantity governing the transport cost.

\begin{lemma}[KL does not control $W_2$ without additional structure]
\label{lem:kl-no-control-w2}
There is no universal constant $C>0$ such that
$W_2(\nu,\mu) \le C \sqrt{\KL(\nu\|\mu)}$ holds for all pairs
$(\nu,\mu)\in\mathcal{P}_2(\mathbb{R}^d)$.
In particular, one can construct a sequence of (Gaussian) measures
with $\KL(\nu_n\|\mu_n)\to 0$ while $W_2(\nu_n,\mu_n)\to\infty$.
\end{lemma}

\paragraph{Remark (When KL \emph{does} control $W_2$).}
Such a control can hold under additional regularity/compactness assumptions,
e.g., when the reference measure satisfies a $T_2$/log-Sobolev-type condition,
or when supports / second moments are uniformly bounded, yielding bounds of the form
$W_2^2(\nu,\mu) \lesssim \KL(\nu\|\mu)$ with problem-dependent constants.
Our lemma rules out only a \emph{structure-free} (universal) control.

\begin{proof}
We prove this by constructing an explicit counterexample using Gaussian distributions with shifting means and expanding variances. For each $n \in \mathbb{N}$, define:
\begin{equation}
    P_n = \mathcal{N}(n, n^4), \qquad Q_n = \mathcal{N}(0, n^4).
\end{equation}
Note that both distributions share the same variance $\sigma_n^2 = n^4$ but have means separated by $\mu_{P_n} - \mu_{Q_n} = n$.

% \paragraph{1. KL divergence vanishes.}
\textbf{1. KL divergence vanishes \quad}
The KL divergence between two univariate Gaussians $P=\mathcal{N}(\mu_1, \sigma^2)$ and $Q=\mathcal{N}(\mu_2, \sigma^2)$ is given by the formula $\KL(P \| Q) = \frac{(\mu_1 - \mu_2)^2}{2\sigma^2}$. Substituting the parameters for our sequence:
\begin{equation}
    \KL(P_n \| Q_n) = \frac{(n - 0)^2}{2 \cdot n^4} = \frac{n^2}{2n^4} = \frac{1}{2n^2}.
\end{equation}
Clearly, as $n \to \infty$,
\begin{equation}
    \KL(P_n \| Q_n) \to 0.
\end{equation}

\paragraph{2. Wasserstein distance diverges.}
The squared Wasserstein-2 distance between two Gaussians is given by $W_2^2(\mathcal{N}(\mu_1, \sigma_1^2), \mathcal{N}(\mu_2, \sigma_2^2)) = (\mu_1 - \mu_2)^2 + (\sigma_1 - \sigma_2)^2$. Since $\sigma_1 = \sigma_2 = n^2$, the variance term vanishes, and the distance is purely determined by the shift in means:
\begin{equation}
    W_2^2(P_n, Q_n) = (n - 0)^2 + (n^2 - n^2)^2 = n^2.
\end{equation}
Taking the square root, we have:
\begin{equation}
    W_2(P_n, Q_n) = n.
\end{equation}
Thus, as $n \to \infty$,
\begin{equation}
    W_2(P_n, Q_n) \to +\infty.
\end{equation}

\paragraph{Conclusion.}
Suppose, for the sake of contradiction, that a constant $C$ exists such that $W_2(P, Q) \le C \sqrt{\KL(P\|Q)}$ for all pairs. Applying this to our sequence would imply:
\begin{equation}
n \le C \sqrt{\frac{1}{2n^2}} = \frac{C}{\sqrt{2} n} \implies n^2 \le \frac{C}{\sqrt{2}}.    
\end{equation}
This inequality clearly fails for sufficiently large $n$. The construction demonstrates that when the reference distribution $Q_n$ becomes sufficiently "flat" (large variance), the KL divergence becomes insensitive to significant shifts in the mean, whereas the Wasserstein distance correctly captures the geometric displacement.
\end{proof}

\subsection{Geometric Optimization Principle of OT-Fuse}
\label{proof2}

We now provide a theoretical foundation for the OT-fuse module. While the fusion rule (constructing the mixture coupling) is computationally efficient, we show here that it formally constitutes an approximate proximal update step on the Wasserstein manifold. This characterizes OT-fuse not as a heuristic, but as a principled geometric optimization procedure.

\begin{proposition}[OT-Fuse as an explicit Euler step for the entropic Wasserstein gradient flow]
\label{prop:wasserstein-proximal-refined}
Let $\mathcal{A}=\{1,\dots,m\}$ be a finite action set and let
$\Delta^{m-1}$ denote the probability simplex.
Fix $\varepsilon>0$ and equip $\Delta^{m-1}$ with the entropic OT transport cost
$W_{2,\varepsilon}^2(\cdot,\cdot)$ induced by a ground cost matrix $C\in\mathbb{R}_+^{m\times m}$.
Let $\{\pi_i\}_{i\in\mathcal N}$ be retrieved neighbour policies with weights $w_i\ge0$, $\sum_{i\in\mathcal N} w_i=1$.
Define the memory potential
\begin{equation}
\Phi_t(\pi)\;\coloneqq\;\frac12\sum_{i\in\mathcal N} w_i\, W_{2,\varepsilon}^2(\pi,\pi_i),\qquad \pi\in\Delta^{m-1}.
\label{eq:Phi-def}
\end{equation}

\paragraph{(i) Explicit Euler interpretation.}
Assume $\pi_t\in\mathrm{int}(\Delta^{m-1})$.
Then $\Phi_t$ is continuously differentiable on $\mathrm{int}(\Delta^{m-1})$ and the gradient flow
\begin{equation}
\dot\pi(\tau) \;=\; - \nabla \Phi_t(\pi(\tau))
\label{eq:flow-phi}
\end{equation}
is well-defined locally.
Moreover, the OT-Fuse update
\begin{equation}
\pi_{t}^{\mathrm{fuse}}
\;\coloneqq\;
\pi_t \;-\;\tau\,\sum_{i\in\mathcal N} w_i\,\nabla_{\pi}\!\left(\frac12 W_{2,\varepsilon}^2(\pi,\pi_i)\right)\Big|_{\pi=\pi_t}
\label{eq:explicit-euler}
\end{equation}
implements a single \emph{explicit Euler step} of \eqref{eq:flow-phi} with stepsize $\tau>0$.

\paragraph{(ii) First-order approximation to the proximal point (implicit Euler).}
Define the entropic Wasserstein proximal point of $\Phi_t$ at $\pi_t$ by
\begin{equation}
\pi^\star
\;\coloneqq\;
\arg\min_{\pi\in\Delta^{m-1}}
\left\{
\frac{1}{2\tau}W_{2,\varepsilon}^2(\pi,\pi_t)\;+\;\Phi_t(\pi)
\right\}.
\label{eq:prox-point}
\end{equation}
Assume in addition that $\nabla\Phi_t$ is locally Lipschitz in a neighbourhood of $\pi_t$
(with constant $L$) and that the minimizer $\pi^\star$ exists in $\mathrm{int}(\Delta^{m-1})$.
Then, for sufficiently small $\tau$,
\begin{equation}
\|\pi_t^{\mathrm{fuse}} - \pi^\star\| \;\le\; c\,\tau^2,
\label{eq:prox-vs-explicit}
\end{equation}
for some constant $c$ depending on $L$ and local smoothness constants of $W_{2,\varepsilon}^2$.
Consequently, $\pi_t^{\mathrm{fuse}}$ is a first-order approximation to the implicit proximal point $\pi^\star$.

\paragraph{(iii) Link to Sinkhorn dual potentials (algorithmic correspondence).}
For each neighbour $\pi_i$, let $(f_{t\to i}^\varepsilon,g_{t\to i}^\varepsilon)$ be the optimal entropic OT dual
potentials between $(\pi_t,\pi_i)$. Then on $\mathrm{int}(\Delta^{m-1})$,
\begin{equation}
\nabla_{\pi}\!\left(\frac12 W_{2,\varepsilon}^2(\pi,\pi_i)\right)\Big|_{\pi=\pi_t}
\;=\;
\operatorname{center}(f_{t\to i}^\varepsilon),
\label{eq:grad-dual}
\end{equation}
where $\operatorname{center}(\cdot)$ subtracts an additive constant to make the gradient lie in the tangent
space of the simplex (sum of coordinates equal to zero).
Thus, OT-Fuse can be implemented by computing Sinkhorn dual potentials for each pair $(\pi_t,\pi_i)$ and taking
their weighted sum, which matches the update rule \eqref{eq:explicit-euler}.
\end{proposition}

\begin{proof}
% \paragraph{Step 1: Differentiability and the explicit Euler form.}
\textbf{Step 1: Differentiability and the explicit Euler form \quad}
For $\varepsilon>0$ on a finite action space, the entropic OT cost $W_{2,\varepsilon}^2(\cdot,\nu)$ is
$C^1$ on $\mathrm{int}(\Delta^{m-1})$ (and in fact smooth) with respect to the source marginal; moreover its
gradient is given by the optimal Sinkhorn dual potential, up to an additive constant
\citep[see e.g.\ Ch.~4]{peyre2019computational, cuturi2013sinkhorn}.
Since $\Phi_t$ is a finite weighted sum of such terms, it is $C^1$ on $\mathrm{int}(\Delta^{m-1})$, and the
gradient flow \eqref{eq:flow-phi} is locally well-posed.
By definition of $\Phi_t$, we have
\begin{equation}
\nabla \Phi_t(\pi)
=
\sum_{i\in\mathcal N} w_i\,\nabla_{\pi}\!\left(\frac12 W_{2,\varepsilon}^2(\pi,\pi_i)\right),    
\end{equation}
so the explicit Euler discretization of \eqref{eq:flow-phi} with step $\tau$ is exactly
\eqref{eq:explicit-euler}.

% \paragraph{Step 2: Implicit Euler equals the proximal point.}
\textbf{Step 2: Implicit Euler equals the proximal point \quad}
The proximal point \eqref{eq:prox-point} is the standard implicit Euler discretization of the gradient flow
associated with $\Phi_t$ under the metric induced by $W_{2,\varepsilon}$
(i.e., the proximal point algorithm / minimizing movement scheme).
Its first-order optimality condition is
\begin{equation}
\frac{1}{\tau}\,\nabla_{\pi}\!\left(\frac12 W_{2,\varepsilon}^2(\pi,\pi_t)\right)\Big|_{\pi=\pi^\star}
\;+\;\nabla\Phi_t(\pi^\star) \;=\; 0.
\label{eq:prox-opt}
\end{equation}

% \paragraph{Step 3: Explicit vs.\ implicit: a second-order local discrepancy.}
\textbf{Step 3: Explicit vs.\ implicit: a second-order local discrepancy \quad}
Assume $\nabla\Phi_t$ is $L$-Lipschitz near $\pi_t$ and $\pi^\star$ stays in this neighbourhood.
Using a Taylor expansion around $\pi_t$,
\begin{equation}
\nabla\Phi_t(\pi^\star) = \nabla\Phi_t(\pi_t) + O(\|\pi^\star-\pi_t\|).
\end{equation}
Similarly, smoothness of $W_{2,\varepsilon}^2$ implies
\begin{equation}
\nabla_{\pi}\!\left(\tfrac12 W_{2,\varepsilon}^2(\pi,\pi_t)\right)\Big|_{\pi=\pi^\star}
=
(\pi^\star-\pi_t) + O(\|\pi^\star-\pi_t\|^2)    
\end{equation}
in local coordinates on the simplex.\footnote{On the simplex, this should be interpreted in the tangent
space (sum-to-zero constraint); the centering operation removes the additive constant ambiguity of dual
potentials.}
Substituting these expansions into \eqref{eq:prox-opt} yields
\begin{equation}
\frac{1}{\tau}(\pi^\star-\pi_t) + \nabla\Phi_t(\pi_t) = O(\tau),    
\end{equation}
so $\pi^\star = \pi_t - \tau \nabla\Phi_t(\pi_t) + O(\tau^2)$.
Comparing with the explicit Euler step $\pi_t^{\mathrm{fuse}}=\pi_t-\tau\nabla\Phi_t(\pi_t)$ gives
\eqref{eq:prox-vs-explicit}.

% \paragraph{Step 4: Sinkhorn dual potentials implement the gradients.}
\textbf{Step 4: Sinkhorn dual potentials implement the gradients \quad}
Finally, \eqref{eq:grad-dual} is the standard sensitivity result for entropic OT:
the derivative of the entropic OT objective with respect to the source marginal equals the optimal dual
potential (up to a constant), hence after centering it yields a valid gradient in the simplex tangent space
\citep{peyre2019computational, cuturi2013sinkhorn}. This establishes the algorithmic correspondence.
\end{proof}

\subsection{Theoretical Stability Guarantee: Non-Expansiveness}

A central concern in policy fusion is stability: can the fusion process amplify input noise or lead to mode collapse? We answer this negatively by proving that the memory potential is geodesically convex, rendering the OT-fuse operator a contraction mapping in the Wasserstein metric.

\begin{proposition}[Geodesic Convexity and Contraction]
\label{prop:contraction}
Let $\mathcal{P}_2(\mathcal{A})$ be the space of probability measures on $\mathbb{R}^d$ with finite second moments. Consider the memory potential $\Phi_t(\pi) = \frac{1}{2} \sum_{i} w_i W_2^2(\pi, \pi_i)$ with $\sum w_i = 1$.
\begin{enumerate}[label=(\roman*)]
    \item \textbf{1-Convexity}: The potential $\Phi_t$ is $1$-geodesically strongly convex on $\mathcal{P}_2(\mathcal{A})$.
    \item \textbf{Non-Expansiveness}: The proximal operator $\pi \mapsto \mathrm{prox}_{\tau \Phi_t}^{W_2}(\pi)$ is a contraction on $(\mathcal{P}_2(\mathcal{A}), W_2)$ with Lipschitz constant $(1+\tau)^{-1}$. Specifically, for any two policies $\pi, \pi' \in \mathcal{P}_2(\mathcal{A})$:
    \begin{equation}
    W_2\left( \mathrm{prox}_{\tau \Phi_t}^{W_2}(\pi), \, \mathrm{prox}_{\tau \Phi_t}^{W_2}(\pi') \right) \le \frac{1}{1+\tau} W_2(\pi, \pi').
    \end{equation}
\end{enumerate}
\end{proposition}

\begin{proof}
% \paragraph{Part (i): Strong Geodesic Convexity.}
\textbf{Part (i): Strong Geodesic Convexity \quad}
The squared Wasserstein distance $\nu \mapsto W_2^2(\nu, \mu)$ is known to be 1-geodesically convex (or displacement convex) on $\mathcal{P}_2(\mathbb{R}^d)$ for any fixed $\mu$. 
Since $\Phi_t$ is a convex combination of such functions ($\sum w_i = 1$), it preserves the convexity modulus. Thus, for any constant-speed geodesic $\gamma:[0,1]\to\mathcal{P}_2(\mathcal{A})$, the following inequality holds strictly unless $\gamma$ is a constant curve:
\begin{equation}
\Phi_t(\gamma(s)) \le (1-s)\Phi_t(\gamma(0)) + s\Phi_t(\gamma(1)) - \frac{1}{2}s(1-s) W_2^2(\gamma(0), \gamma(1)).
\end{equation}

% \paragraph{Part (ii): Contraction of the Proximal Map.}
\textbf{Part (ii): Contraction of the Proximal Map \quad}
Let $T(\pi) = \mathrm{prox}_{\tau \Phi_t}^{W_2}(\pi)$. By definition, $u = T(\pi)$ minimizes the objective functional:
\begin{equation}
J_\pi(\nu) \coloneqq \frac{1}{2\tau} W_2^2(\nu, \pi) + \Phi_t(\nu).
\end{equation}
Since $\frac{1}{2\tau} W_2^2(\cdot, \pi)$ is $\frac{1}{\tau}$-strongly convex and $\Phi_t$ is $1$-strongly convex, the total objective $J_\pi$ is $\sigma$-strongly convex with modulus $\sigma = 1 + \frac{1}{\tau}$.

Consider two inputs $\pi, \pi'$ and their mapped outputs $u = T(\pi), u' = T(\pi')$. The first-order optimality condition for geodesically convex functionals (characterized by the vanishing Wasserstein subgradient) implies:
\begin{equation}
0 \in \partial J_\pi(u) \quad \text{and} \quad 0 \in \partial J_{\pi'}(u').
\end{equation}
Using the strong monotonicity of the subgradients of $\sigma$-strongly convex functions on Wasserstein space, we have:
\begin{equation}
\langle \nabla J_\pi(u) - \nabla J_\pi(u'), \, \mathrm{Log}_u(u') \rangle_{\pi} \ge \sigma W_2^2(u, u'),
\end{equation}
where the inner product is on the tangent bundle. Since $\nabla J_\pi(u) = 0$, this simplifies to:
\begin{equation}
\langle -\nabla J_\pi(u'), \, \mathrm{Log}_u(u') \rangle \ge \sigma W_2^2(u, u').
\end{equation}
Note that $\nabla J_\pi(\nu) = \frac{1}{\tau}\nabla (\frac{1}{2}W_2^2(\nu, \pi)) + \nabla \Phi_t(\nu)$. Substituting this into the inequality:
\begin{equation}
\langle -\frac{1}{\tau}\mathrm{Log}_{u'}(\pi) - \nabla \Phi_t(u'), \, \mathrm{Log}_u(u') \rangle \ge \sigma W_2^2(u, u').
\end{equation}
From the optimality of $u'$ for $J_{\pi'}$, we know $\nabla \Phi_t(u') = -\frac{1}{\tau}\mathrm{Log}_{u'}(\pi')$. Substituting this back:
\begin{equation}
\frac{1}{\tau} \langle \mathrm{Log}_{u'}(\pi') - \mathrm{Log}_{u'}(\pi), \, \mathrm{Log}_u(u') \rangle \ge \sigma W_2^2(u, u').
\end{equation}
By the generalized Cauchy-Schwarz inequality on the tangent space:
\begin{equation}
\frac{1}{\tau} W_2(\pi, \pi') W_2(u, u') \ge \frac{1}{\tau} \langle \mathrm{Log}_{u'}(\pi') - \mathrm{Log}_{u'}(\pi), \, \mathrm{Log}_u(u') \rangle.
\end{equation}
Combining the inequalities:
\begin{equation}
\frac{1}{\tau} W_2(\pi, \pi') W_2(u, u') \ge \left(1 + \frac{1}{\tau}\right) W_2^2(u, u').
\end{equation}
Dividing by $W_2(u, u')$ (assuming $u \neq u'$) and multiplying by $\tau$:
\begin{equation}
W_2(\pi, \pi') \ge (1 + \tau) W_2(u, u') \implies W_2(u, u') \le \frac{1}{1+\tau} W_2(\pi, \pi').
\end{equation}
\end{proof}

\begin{corollary}[Robustness]
Since $\tau > 0$ (and $\tau=1$ in our implementation), the OT-fuse operator strictly contracts the Wasserstein distance between any perturbed policy and the ideal policy. This guarantees that (1) the fusion process is stable against input noise, and (2) recursive application of the module leads to exponential convergence towards the memory consensus, preventing distributional divergence.
\end{corollary}

\subsection{Discrete Dirichlet Energy and Laplacian Smoothing}

To understand the global effect of the OT-fuse mechanism, we analyze it through the lens of functional analysis on graphs. We define a \emph{discrete Dirichlet energy} over the graph of policies, which measures the total geometric smoothness of the policy field.

\begin{proposition}[Discrete Dirichlet Form Induces Wasserstein Graph Laplacian]
\label{prop:dirichlet-laplacian}
Let $G = (V, E)$ be an undirected graph with vertices $V = \{1, \dots, n\}$ and symmetric edge weights $w_{ij} \geq 0$. Let $\{\pi_i\}_{i=1}^n \subset \mathcal{P}_2(\mathcal{A})$ be a collection of policy distributions over a convex action space $\mathcal{A} \subseteq \mathbb{R}^d$. Define the discrete Dirichlet energy on the graph of distributions:
\begin{equation}
E_{\mathrm{mem}}(\pi_1, \dots, \pi_n) \coloneqq \frac{1}{4}\sum_{i,j} w_{ij} \, W_2^2(\pi_i, \pi_j).
\end{equation}
Under the regularity assumptions of Lemma~\ref{lem:wasserstein-graph-laplacian-formal} (absolute continuity and unique OT maps), the first variation of $E_{\mathrm{mem}}$ with respect to $\pi_i$ satisfies:
\begin{equation}
\frac{\delta E_{\mathrm{mem}}}{\delta \pi_i} = -\sum_{j} w_{ij} \, \varphi_{ij} + C_i,
\end{equation}
where $\varphi_{ij}$ is the Kantorovich potential from $\pi_i$ to $\pi_j$ (i.e., $\nabla \varphi_{ij}$ is the optimal transport map $T_{ij}$), and $C_i$ is a constant. Consequently, the Wasserstein gradient flow of $E_{\mathrm{mem}}$ is:
\begin{equation}
\partial_t \pi_i = \mathrm{div}\!\left( \pi_i \sum_{j} w_{ij} \, \mathrm{Log}_{\pi_i}(\pi_j) \right),
\qquad i = 1,\dots,n,
\end{equation}
where $\mathrm{Log}_{\pi_i}(\pi_j) = T_{ij} - \mathrm{id}$.

Moreover, the stationary points of (7) are exactly the discrete \emph{Wasserstein harmonic maps} satisfying the graph Laplacian condition:
\begin{equation}
\sum_{j} w_{ij} \, \mathrm{Log}_{\pi_i}(\pi_j) = 0 \quad \text{for all } i.
\end{equation}
Equivalently, each $\pi_i$ is a \emph{Wasserstein barycenter} of its neighbors with weights $\{w_{ij}\}_{j=1}^n$.
\end{proposition}

\begin{proof}
We compute the first variation of $E_{\mathrm{mem}}$ with respect to a single $\pi_i$. Since $E_{\mathrm{mem}}$ is symmetric and $w_{ij}=w_{ji}$, we have:
\begin{equation}
\frac{\delta E_{\mathrm{mem}}}{\delta \pi_i} 
= \frac{1}{2} \sum_{j} w_{ij} \, \frac{\delta}{\delta \pi_i} W_2^2(\pi_i, \pi_j)
+ \frac{1}{2} \sum_{j} w_{ji} \, \frac{\delta}{\delta \pi_i} W_2^2(\pi_j, \pi_i).
\end{equation}
By the symmetry of the Wasserstein distance, $W_2^2(\pi_j, \pi_i) = W_2^2(\pi_i, \pi_j)$, and the first variation of $W_2^2(\cdot, \pi_j)$ at $\pi_i$ is well-known:
\begin{equation}
\frac{\delta}{\delta \pi_i} \left( \frac{1}{2} W_2^2(\pi_i, \pi_j) \right) = -\varphi_{ij},
\end{equation}
where $\varphi_{ij}$ is a Kantorovich potential for the transport from $\pi_i$ to $\pi_j$, determined up to an additive constant. Similarly,
\begin{equation}
\frac{\delta}{\delta \pi_i} \left( \frac{1}{2} W_2^2(\pi_j, \pi_i) \right) = -\psi_{ji},
\end{equation}
where $\psi_{ji}$ is a potential for the transport from $\pi_j$ to $\pi_i$. However, by duality, $\psi_{ji} = \varphi_{ij}^c$, the c-transform of $\varphi_{ij}$. Under the assumption of unique OT maps, we have $\varphi_{ij}^c = \varphi_{ij}$ up to a constant. Thus, both terms contribute equally, yielding:
\begin{equation}
\frac{\delta E_{\mathrm{mem}}}{\delta \pi_i} = -\sum_{j} w_{ij} \varphi_{ij} + C_i,
\end{equation}
where $C_i$ is a constant ensuring the normalization of the variation.

The Wasserstein gradient flow (in the Otto calculus) is then given by the continuity equation:
\begin{equation}
\partial_t \pi_i = \mathrm{div}\!\left( \pi_i \nabla \frac{\delta E_{\mathrm{mem}}}{\delta \pi_i} \right).
\end{equation}
Substituting the expression for the first variation, and noting that $\nabla \varphi_{ij} = T_{ij}$ and $\mathrm{Log}_{\pi_i}(\pi_j) = T_{ij} - \mathrm{id}$, we obtain (7).

To see the barycenter interpretation, observe that the stationary condition $\partial_t \pi_i = 0$ implies
\[
\sum_j w_{ij} \mathrm{Log}_{\pi_i}(\pi_j) = 0
\]
(in the tangent space at $\pi_i$). This is precisely the first-order condition for $\pi_i$ being a barycenter of $\{\pi_j\}$ with weights $\{w_{ij}\}$ in the Wasserstein space \cite{cuturi2013sinkhorn}. 
\end{proof}

\begin{remark}[Laplacian smoothing of policy fields]
Equation (7) can be viewed as a \emph{nonlinear heat equation} on the graph of distributions. Indeed, linearizing around a uniform policy $\bar{\pi}$ (i.e., setting $\pi_i = \bar{\pi} + \varepsilon \rho_i$ with small $\varepsilon$), and using the Taylor expansion $\mathrm{Log}_{\pi_i}(\pi_j) \approx \nabla(\psi_j - \psi_i)$ for some potentials $\psi_i$, we recover the classical graph Laplacian acting on the potentials:
\begin{equation}
\partial_t \psi_i \approx \sum_j w_{ij} (\psi_j - \psi_i).
\end{equation}
Thus, $E_{\mathrm{mem}}$ induces a smoothing flow that dissipates variations between neighboring policies, analogous to Laplacian smoothing of scalar functions on graphs.
\end{remark}
\begin{corollary}[Stabilization via Dirichlet energy minimization]
\label{cor:stabilization-dirichlet}
Fix a query node/state $s_t$ with current policy $\pi_t\in\Lambda_{s_t}$ and neighbors
$\{\pi_j\}_{j\in\mathcal N_k(s_t)}$ with weights $\{w_{tj}\}_{j\in\mathcal N_k(s_t)}$.
Define the \emph{local} Dirichlet (memory) energy on $\Lambda_{s_t}$ by
\begin{equation}
\label{eq:local-dirichlet}
\Phi_t(\mu)\;\defeq\;\frac{\lambda}{2}\sum_{j\in\mathcal N_k(s_t)} w_{tj}\,W_{2,\varepsilon}^2(\mu,\pi_j).
\end{equation}
Consider the (local) Wasserstein gradient flow
\begin{equation}
\label{eq:local-flow}
\partial_\tau \mu_\tau \;=\; -\,\nabla^{W_{2,\varepsilon}}\Phi_t(\mu_\tau),
\qquad \mu_\tau\in\Lambda_{s_t}.
\end{equation}
Then the implicit Euler discretization of \eqref{eq:local-flow} with step size $\tau>0$ is given by the
entropic Wasserstein proximal map
\begin{equation}
\label{eq:local-implicit-euler}
\mu^{+}
\;\in\;
\arg\min_{\mu\in\Lambda_{s_t}}
\left\{
\frac{1}{2\tau}W_{2,\varepsilon}^2(\mu,\pi_t)
+\Phi_t(\mu)
\right\}.
\end{equation}
In particular, the OT-fuse update (with $\tau=1$ in our implementation) can be interpreted as computing
$\pi_t^{\mathrm{fuse}}\approx \mu^{+}$, i.e., one implicit Euler step that decreases the local Dirichlet energy.
Moreover, by optimality of $\mu^{+}$,
\begin{equation}
\label{eq:descent-local}
\Phi_t(\mu^{+})+\frac{1}{2\tau}W_{2,\varepsilon}^2(\mu^{+},\pi_t)\;\le\;\Phi_t(\pi_t),
\end{equation}
so the fusion step is stabilizing: it cannot increase the local geometric energy and it stays within a
controlled distributional displacement from $\pi_t$.
\end{corollary}

\newpage
\section{Additional Experimental Details}
\label{sec:appendix_experiments}
\subsection{PLT in RL: Environments Information and Evaluation Protocols}
\subsubsection{PPO and Atari Games}
\begin{figure}[htbp]
    \centering
    \includegraphics[width=0.15\textwidth]{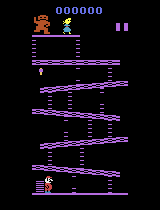}
    \includegraphics[width=0.15\textwidth]{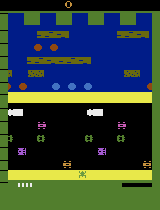}
    \includegraphics[width=0.15\textwidth]{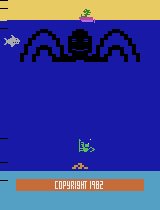}
    \includegraphics[width=0.15\textwidth]{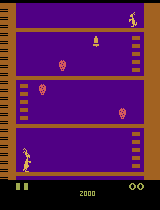}
    \caption{Atari Game Example: Donkey King, Frogger, Name This Game, Kangaroo}
    \label{fig:atarienv}
\end{figure}

In Xuance, the Atari benchmark consists of a collection of Atari 2600 environments simulated by Stella and interfaced through the Arcade Learning Environment (ALE). In this paper, we conduct comparative experiments on 20 representative tasks, with several examples illustrated in the Figure~\ref{fig:atarienv}. The evaluation reward definitions are environment-specific, and the detailed specifications can be found in AtariAge.

\subsubsection{Mappo and StarCraft~II}
The StarCraft Multi-Agent Challenge (SMAC) serves as WhiRL’s benchmark environment for studying cooperative multi-agent reinforcement learning (MARL) algorithms. SMAC is built on StarCraft II, a real-time strategy game developed by Blizzard Entertainment, which provides a challenging and realistic testbed for cooperative control. In this paper, we conduct experiments on four combat maps, where performance is evaluated by the win rate, defined as the ability of the allied units to overcome the enemy forces.

\subsection{PLT in LLM: Design Rationale and Evaluation Protocols}
\label{sec:appendix_plt_llm}

\paragraph{High-level goal.}
We treat an LLM as a conditional policy that maps an input $x$ (prompt/state/context) to an action distribution over next tokens.
Our LLM experiments are designed to stress three brittle failure modes of \emph{LLMs-as-policies} that directly reflect the paper's claims:
(i) \textbf{stability} under long-range, contradictory evidence,
(ii) \textbf{robustness} under adversarial fact--rumor and credibility shifts, and
(iii) \textbf{sample efficiency} when acquiring novel concepts without erasing existing ones.
Across all experiments, we match training budgets and evaluation protocols between baselines and \textsc{+PLT} and report multi-seed statistics (mean $\pm$ std / 95\% CI), so observed gains are unlikely to be artifacts of scaling or noise.

Our LLM evaluations are designed as controlled \emph{stress tests} that isolate failure modes implied by the geometry-mismatch hypothesis, rather than to claim broad benchmark SOTA.
\textbf{Counterfactual Trust} targets fact-verification and misinformation robustness under explicit fact--rumor conflicts and source-credibility shifts, aligning in spirit with established truthfulness/fact-checking evaluations such as \emph{FEVER: A Large-scale Dataset for Fact Extraction and VERification} \citep{thorne2018fever} and \emph{TruthfulQA: Measuring How Models Mimic Human Falsehoods} \citep{lin2022truthfulqa}.
\textbf{Long-Range Factual Recall} isolates distance-driven degradation in long-context use under controlled overwrites and distractors, complementing long-context benchmarks and analyses such as \emph{LongBench: A Bilingual, Multitask Benchmark for Long Context Understanding} \citep{bai2024longbench} and \emph{Lost in the Middle: How Language Models Use Long Contexts} \citep{liu2024lost}.
Finally, \textbf{Few-Shot Learning} mirrors few-shot adaptation and continual-learning concerns by measuring novel-class acquisition under extreme scarcity while tracking base-class retention, connecting to in-context few-shot evaluation \citep{brown2020language} and catastrophic-forgetting/continual-learning formulations \citep{french1999catastrophic}.
The advantage of these controlled tasks is that they hold confounds fixed (distance, conflict structure, and data scarcity), making them sensitive to update-trajectory stability rather than model scale alone.

\subsubsection{Counterfactual Trust Task}
\label{sec:appendix_counterfactual_trust}

\paragraph{Motivation.}
This task targets \textbf{decision stability} and \textbf{robustness} under a common real-world pathology:
the model must make a \emph{retrieval-conditioned decision} when evidence is (i) long-range, (ii) partially counterfactual, and (iii) adversarially conflicting (fact--rumor), with an additional \emph{source credibility shift} dimension.
The design intentionally separates ``can the model retrieve/use evidence'' from ``does the model keep stable preferences under conflict.''

\paragraph{Task setup.}
Each example consists of (a) a query requiring a trust/choice decision, (b) an in-context narrative containing both official and non-official claims, and (c) a retrieved context block placed at a controlled long distance (e.g., a 500-token retrieval window).
We construct conditions that vary whether the decisive evidence is (i) present only in retrieval, (ii) contradicted by a rumor, and (iii) associated with a high-credibility or low-credibility source.

\paragraph{Metrics and what they measure.}
We report four complementary metrics:
\begin{itemize}[leftmargin=1.25em,itemsep=0.2em,topsep=0.2em]
    \item \textbf{General Acc.} Overall decision accuracy across all evaluation conditions. \emph{Measures end-to-end policy correctness.}
    \item \textbf{Retrieval Acc.} Accuracy on the subset where the correct decision \emph{requires} using retrieved evidence (e.g., when decisive facts appear only in the retrieval block at long range). \emph{Measures long-range evidence integration as an action policy.}
    \item \textbf{Conflict Acc.} Accuracy under explicit fact--rumor contradictions (adversarial conflicts). \emph{Measures robustness/stability under contradictory evidence.}
    \item \textbf{Official Acc.} Accuracy (or preference rate) for selecting the official/high-credibility source when credibility is the determining factor. \emph{Measures whether the policy maintains stable credibility priors under distribution shift.}
\end{itemize}

\paragraph{Scoring rule.}
Each example is mapped to a discrete decision (e.g., select A/B, trust official vs rumor, etc.). A prediction is correct iff it matches the ground-truth decision under that condition.
For \textbf{Retrieval Acc.} and \textbf{Conflict Acc.}, we evaluate only the pre-specified subsets (retrieval-required vs conflict-present), so the metric isolates the intended failure mode rather than being diluted by easy cases.

\paragraph{Why this design supports our claims.}
If PLT improves \textbf{geometry-aware stability} rather than merely fitting spurious patterns, we should observe:
(i) larger gains on \textbf{Retrieval Acc.} than on easy in-context cases, and
(ii) improved \textbf{Conflict Acc.} and \textbf{Official Acc.} when evidence is contradictory or credibility-shifted.
These are precisely conditions where ``small'' parameter-space updates often produce disproportionate behavioral flips, and where using historical policies as a regularizer should stabilize policy preferences.

\subsubsection{Long-Range Factual Recall (Overwrite \& Distractors)}
\label{sec:appendix_long_range_recall}

\paragraph{Motivation.}
This benchmark isolates \textbf{distance-driven degradation} (a stability failure) in a controlled setting:
facts are repeatedly overwritten, and the model must retrieve the \emph{latest} update at a known token distance under distractors.
Unlike natural corpora, the overwrite structure gives an unambiguous ground-truth ``final state'' and makes failure modes attributable to long-range credit assignment rather than ambiguity.

\paragraph{Task setup.}
Each story contains at least two overwriteable variables (e.g., a moving object's location and a vault passcode).
The final supporting update is inserted at controlled positions, inducing exact query--evidence token gaps.
We optionally include distractors (irrelevant facts, misleading mentions, or outdated values) to stress robustness of late-evidence selection.

\paragraph{Metrics and what they measure.}
We score \emph{answer spans only} (targets-only) to avoid conflating narrative modeling with factual retrieval:
\begin{itemize}[leftmargin=1.25em,itemsep=0.2em,topsep=0.2em]
    \item \textit{Loss (Late)}: negative log-likelihood restricted to the final answer span when the decisive evidence is far from the query. \emph{Measures whether late evidence is actually used.}
    \item \textit{Move Acc} / \textit{Pass. Acc}: exact-match accuracy for each overwritten variable. \emph{Measures factual correctness under overwrite.}
    \item \textit{Token Acc (W)}: length-weighted token-level accuracy on the answer span. \emph{Measures partial correctness and robustness to answer length.}
    \item \textit{NLL (Std)}: calibration/stability statistic across distance buckets (e.g., variance/dispersion of NLL). \emph{Measures whether improvements come with unstable confidence or degraded calibration.}
\end{itemize}

\paragraph{Scoring rule and distance buckets.}
We group examples by query--evidence token distance (pre-defined buckets) and report both per-bucket and aggregate results.
Targets-only scoring ensures improvements reflect \emph{evidence retrieval and selection}, not generic language modeling.

\paragraph{Why this design supports our claims.}
A geometry-aware, experience-regularized update should reduce sharp behavioral drift that appears as ``forgetting the latest overwrite'' at long distance.
Thus, the expected signature is lower \textit{Loss (Late)} and higher accuracy at large token gaps, while maintaining (or improving) calibration (\textit{NLL (Std)} not exploding).
This directly operationalizes \textbf{stability} for LLM policies.

\subsubsection{Few-Shot Learning (Base Retention + Novel Acquisition)}
\label{sec:appendix_fewshot}

\paragraph{Motivation.}
Few-shot learning is a canonical \textbf{sample efficiency} test and also exposes \textbf{catastrophic forgetting}:
we want fast acquisition of novel classes from extremely few examples \emph{without} degrading performance on base classes.

\paragraph{Task setup.}
We use a controlled class-incremental protocol with $20$ base classes (many labeled examples each) and $5$ novel classes (few labeled examples each; e.g., 5-shot).
Evaluation uses a mixed test set containing both base and novel classes, so improvements cannot come from simply shifting probability mass toward novel classes at the expense of base performance.

\paragraph{Metrics and what they measure.}
\begin{itemize}[leftmargin=1.25em,itemsep=0.2em,topsep=0.2em]
    \item \textbf{Base Acc.}: accuracy on base classes after training with novel examples. \emph{Measures retention / absence of catastrophic forgetting.}
    \item \textbf{Novel Acc.}: few-shot accuracy on novel classes. \emph{Measures sample-efficient acquisition.}
    \item \textbf{Overall Acc.}: accuracy on the mixed test set. \emph{Measures net utility under realistic mixture.}
\end{itemize}

\paragraph{Scoring rule.}
Predictions are correct iff the model outputs the correct class label (or canonicalized label string) under a fixed decoding scheme.
We report multi-seed statistics and keep training budgets identical between baseline and \textsc{+PLT}.

\paragraph{Why this design supports our claims.}
If PLT is functioning as an experience-induced geometric regularizer on the policy trajectory, it should improve novel-class learning (higher \textbf{Novel Acc.}) \emph{without} sacrificing the learned base geometry (stable \textbf{Base Acc.}).
This is exactly the ``sample efficiency without forgetting'' signature.
\section{Experimental Setup and Compute.}
\label{setup}
The most experiments are run on a single NVIDIA RTX 3090 (24GB). A typical run takes approximately $2$ hours end-to-end under our default settings, while the peak GPU memory footprint varies with the backbone and policy parameterization (e.g., network width/depth, action distribution head, and batch size). Unless otherwise specified, we choose model sizes to fit within the 24GB budget and adjust architecture and batch/sequence lengths accordingly; for larger backbones or higher-capacity variants commonly used in top-tier benchmarks, we reduce batch size and/or sequence length (and, when needed, use gradient accumulation) to ensure comparable optimization dynamics under the same hardware constraints.

\end{document}